\documentclass{article}
\usepackage{iclr2027_conference,times}

\usepackage{hyperref}
\usepackage{url}

\usepackage{graphicx}
\usepackage{amsmath}
\usepackage{amssymb}
\usepackage{booktabs}
\usepackage{multirow}
\usepackage{array}
\usepackage{tabularx}
\usepackage{colortbl}
\usepackage{xspace}
\usepackage{capt-of}
\usepackage{float}

\definecolor{bitragray}{gray}{0.92}
\definecolor{gaincolor}{gray}{0.35}
\newcommand{\mypm}[1]{%
  \nobreak\hspace{0.12em}%
  {\normalfont\small\color{gaincolor}(#1)}%
}

\newcommand{\eg}{\emph{e.g.}\xspace}
\newcommand{\ie}{\emph{i.e.}\xspace}

\title{Attention Meets Artifacts: Bi-level \\ Temporal Re-Alignment for AIGV Detection}

\author{\textbf{Mingyi Zhu}$^{1,*,\ddagger}$, \textbf{Jiamu Sun}$^{2,*}$, \textbf{Ke-Yue Zhang}$^{2}$, \textbf{Changshuo Wang}$^{1}$, \textbf{Haozhen Yan}$^{1}$, \\
\textbf{Mingwei Bi}$^{2}$, \textbf{Taiping Yao}$^{2}$, \textbf{Shouhong Ding}$^{2}$, \textbf{Ran Yi}$^{1}$, \textbf{Lizhuang Ma}$^{1,\dagger}$ \\[4pt]
\normalfont $^{1}$Shanghai Jiao Tong University \qquad $^{2}$Tencent Youtu Lab
}

\iclrfinalcopy


\begin{document}

\maketitle

\makeatletter
\begingroup
\renewcommand\thefootnote{}%
\long\def\@makefntext#1{\noindent#1}%
\begin{NoHyper}%
\footnote{$^{*}$Equal contribution.\quad $^{\dagger}$Corresponding author.\quad $^{\ddagger}$Work done during an internship at Tencent Youtu Lab.}%
\end{NoHyper}%
\addtocounter{footnote}{-1}%
\endgroup
\makeatother

\begin{center}
    \vspace{-1.0em}
    \includegraphics[width=0.95\linewidth]{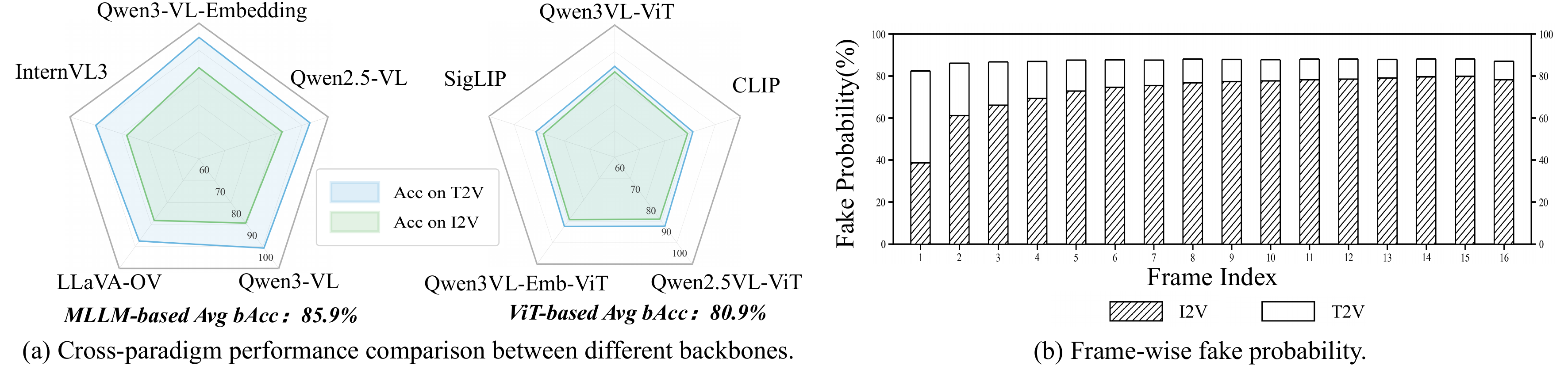}
    \vspace{-0.5em}
    \captionof{figure}{
\textbf{Key observations across video-generation paradigms.}
(a) MLLM-based detectors outperform ViT-based ones, yet show pronounced cross-paradigm imbalance, especially on I2V.
(b)~Frame-level fake probabilities stay uniform for T2V but increase toward later frames for I2V.
}
    \label{fig:key_observation}
\end{center}
\suppressfloats[t]

\begin{abstract}
Recent advances in video generation have raised growing security concerns, making AI-generated video (AIGV) detection increasingly essential. Existing methods predominantly rely on Multi-modal Large Language Models (MLLMs), but overlook the discrepancies among samples produced by different generation paradigms. Empirically, we find that MLLM-based detectors exhibit pronounced performance imbalance across different generation paradigms, with a notable weakness on image-to-video (I2V) samples. We attribute this to \textbf{Temporal Artifact--Attention Misalignment}. In particular, unlike entirely synthesized T2V samples, I2V samples are conditioned on a real initial image, and thus the forgery artifacts become progressively more pronounced toward later frames. 
The LLM decoder, however, attends predominantly to earlier frames owing to its causal attention mechanism; as a result, the most discriminative forgery cues in later frames are left largely unattended. To accommodate diverse generation paradigms, we propose a joint optimization strategy termed \textbf{Bi-level Temporal Re-Alignment (BiTRA)} that operates at both the extrinsic and intrinsic levels.
Specifically, at the extrinsic level, we introduce \emph{``Selective Hierarchical Artifact Injection''}, an adaptive query mechanism that establishes an additional cross-attention pathway for global forgery information access, leveraging a temporal-artifact prior for discriminative information selection. At the intrinsic level, \emph{``Temporal Attention Smoother''} is guided by the Kullback-Leibler margin loss to mitigate the excessive attention bias inherent in the LLM decoder. Extensive experiments demonstrate the effectiveness of our designs on all generation paradigms and confirm our superiority over existing state-of-the-art methods. Code is available at \url{https://github.com/123zmyzzz/BiTRA}.
\end{abstract}

\section{Introduction}

Video generation~\citep{singer2022make,ho2022imagen,blattmann2023stable,xing2024dynamicrafter} has rapidly evolved, enabling synthetic videos with higher visual fidelity. While these developments greatly expand the capabilities of AI-generated video (AIGV), they also pose growing challenges to digital media forensics, making reliable AIGV detection increasingly essential.
Previous AIGV detection methods focus on exploring spatial and temporal cues, which can be divided into discriminative representation learning~\citep{battocchio2025advance,kundu2025towards,chen2026demamba,li2026preserving,feng2026cocovideo} and explicit forensic prior modeling~\citep{zheng2025d3,ben2026training,corvi2026seeing,interno2026ai,zhang2026physics}.
Recent advances in large-scale multimodal pretraining~\citep{alayrac2022flamingo,lin2024video} have established Multimodal Large Language Models (MLLMs) as a promising framework for AIGV detection~\citep{tanvideoveritas}. 
Leveraging the strong multimodal perception and reasoning capabilities, recent approaches enhance forgery discrimination through fine-grained artifact supervision~\citep{li2026skyra}, artifact-aware reward design~\citep{park2026vidguardr}, and evidence-driven agentic reasoning~\citep{lihermes}.
Despite these advances, they still largely treat videos from different generation paradigms uniformly, overlooking the intrinsic differences between their generation processes. 
Our empirical analysis further reveals that, while MLLM-based detectors outperform ViT-based detectors overall, they exhibit a pronounced cross-paradigm imbalance, with notably weaker performance on image-to-video (I2V).

\begin{figure}[t]
    \centering
    \includegraphics[width=0.98\textwidth]{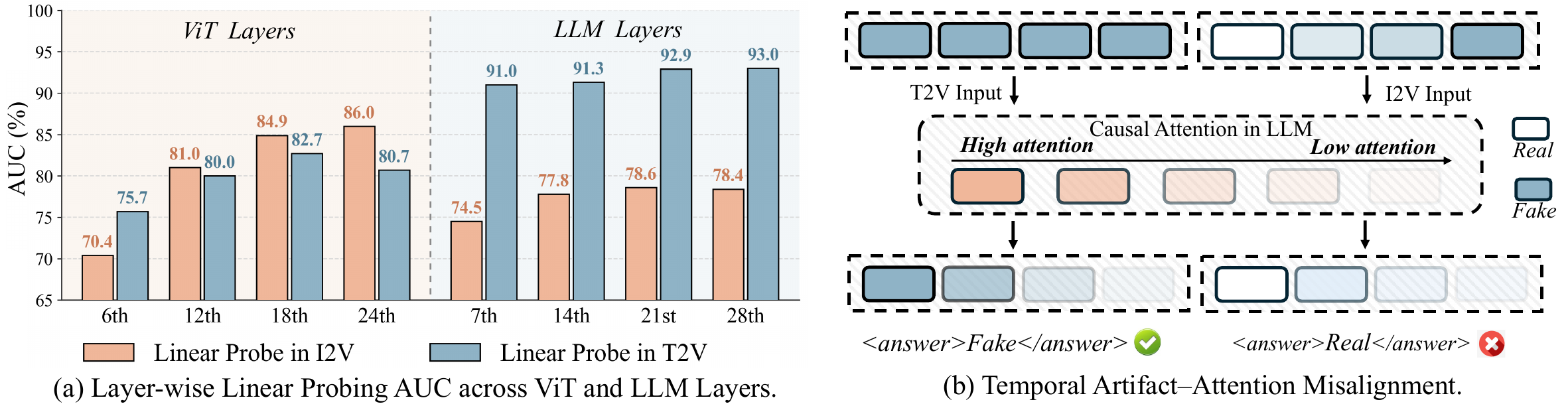}
    \vspace{-0.3em}
    \caption{
    \textbf{Temporal Artifact-Attention Misalignment.}
    (a) Layer-wise linear probing on the frozen Qwen3-VL-Embedding-2B: I2V forgery evidence is strengthened within the ViT but sharply weakened in the LLM, whereas T2V evidence is further enhanced.
    (b) Under native causal attention, the prediction token is biased toward early frames, misaligned with the later-emerging I2V artifacts.
    }
    \label{fig:misalignment}
\end{figure}

To uncover the origin of this imbalance, we analyze it from two complementary perspectives:
(i) how forgery artifacts differ across generation paradigms, and (ii) how MLLMs process these paradigm-dependent artifacts.
First, we apply representative SOTA AIGI detectors, including Effort~\citep{yan2024orthogonal} and DDA~\citep{chen2025dual}, to each frame of generated videos, revealing similar temporal patterns across detectors and among generators within the same generation paradigm (Fig.~\ref{fig:supp_frame_probability} in the appendix).
Concretely, as shown in Fig.~\ref{fig:key_observation}(b), frame-wise fake probabilities remain relatively uniform over frames in T2V videos, whereas in I2V videos they start markedly lower and progressively increase over subsequent frames.
This difference stems from their distinct conditioning mechanisms: T2V synthesizes all frames solely from a text prompt, whereas I2V is additionally anchored to a real initial frame, whose realistic visual cues dominate the early frames but gradually fade as generation proceeds, making later frames increasingly deviate from real-image statistics and thus more detectable. Second, layer-wise linear probing on the
frozen Qwen3-VL-Embedding-2B shows that probing performance generally improves with depth in the visual encoder, with a relatively small gap between the two paradigms. However, comparing the ViT output with early LLM decoder representations reveals a substantial decrease in probing performance for I2V videos and an increase for T2V videos, widening the cross-paradigm performance gap, as shown in Fig.~\ref{fig:misalignment}(a). 

Moreover, our further analysis reveals that the LLM decoder exhibits a pronounced attention bias toward early-frame visual tokens, assigning substantially less attention to later frames.
As discussed by~\citet{tian2025identifying}, this bias primarily originates from the causal self-attention mechanism and is widely observed in open-source MLLMs~\citep{liu2023lost,listructural} (Fig.~\ref{fig:supp_layerwise_attention} in the appendix).
Such a bias is largely harmless for T2V videos, whose artifacts are uniformly distributed, but detrimental for I2V videos, whose most discriminative artifacts emerge precisely in the under-attended later frames. 
We therefore attribute the cross-paradigm performance disparity to \textbf{Temporal Artifact-Attention Misalignment}, where the LLM's early-frame attention bias fails to align with the divergent temporal artifact distributions of different generation paradigms (Fig.~\ref{fig:misalignment}(b)).

However, naive remedies, \ie, modifying the causal attention mask~\citep{tian2025identifying} or discarding early frames~\citep{kang2025see}, fail to resolve this issue, as they disrupt the pretrained causal information flow or discard the leading I-frames crucial for video representation learning (Tab.~\ref{tab:supp_frame_dropping} and Tab.~\ref{tab:supp_attention_variants} in the appendix).
To address this issue, we propose \textbf{Bi-level Temporal Re-Alignment (BiTRA)}, a joint optimization strategy that operates at both the extrinsic and intrinsic levels. 
At the extrinsic level, \textbf{Selective Hierarchical Artifact Injection (SHAI)} establishes an additional cross-attention pathway for global forgery information access and leverages the temporal artifact prior to guide discriminative information selection. 
At the intrinsic level, \textbf{Temporal Attention Smoother (TAS)} employs a Kullback-Leibler margin loss to mitigate excessive temporal attention bias inherent in the LLM decoder. 
In summary, our key contributions are three-fold:

\begin{itemize}

    \item We reveal a pronounced cross-paradigm disparity in MLLM-based AIGV detectors and attribute it to Temporal Artifact-Attention Misalignment.

    \item We propose Bi-level Temporal Re-Alignment (BiTRA), equipped with Selective Hierarchical Artifact Injection (SHAI) and Temporal Attention Smoother (TAS).

    \item Extensive experiments demonstrate the state-of-the-art performance of BiTRA on three popular AIGV datasets.

\end{itemize}

\section{Related Work}

\subsection{AI-Generated Video Detection}
Forgery detection has evolved from Deepfake detection ~\citep{8630787,li2020face,haliassos2021lips,Sun_2026_CVPR}
to AIGI detection ~\citep{wang2020cnn,ojha2023towards,wang2023dire,tan2024rethinking,zhang2025generalizable},
and more recently to AIGV detection. Conventional AIGV detectors
can be divided into two categories: spatio-temporal representation
learning~\citep{bai2024ai,ma2024decof,he2024exposing,liu2024turns,chang2024matters,ji2024distinguish,kundu2025towards,chen2026demamba}
and prior-based forensic modeling~\citep{zheng2025d3,ben2026training,interno2026ai,zhang2026physics,corvi2026seeing,fang2026real}.

\subsection{MLLM-based AI-Generated Video Detection}
Leveraging strong visual understanding and cross-modal reasoning, MLLMs have emerged as a promising framework for AIGV detection. Existing methods mainly follow two directions:
discriminative representation learning~\citep{song2024learning}
and post-training optimization through supervised fine-tuning and
reinforcement learning~\citep{wen2025busterx,wen2025busterx++}. Specifically, VidGuard-R1~\citep{park2026vidguardr} employs GRPO with artifact-aware rewards; Skyra~\citep{li2026skyra} combines fine-grained supervision with SFT and RL; VideoVeritas~\citep{tanvideoveritas} adopts perceptual RL to enhance local artifact perception; and Hermes~\citep{lihermes} introduces evidence-driven planning and aggregation for interpretable detection.
Despite these advances, current methods remain largely paradigm-agnostic, disregarding the intrinsic discrepancies in their underlying generation processes.

\section{Method}

\begin{figure}[t]
    \centering
    \includegraphics[width=0.98\textwidth]{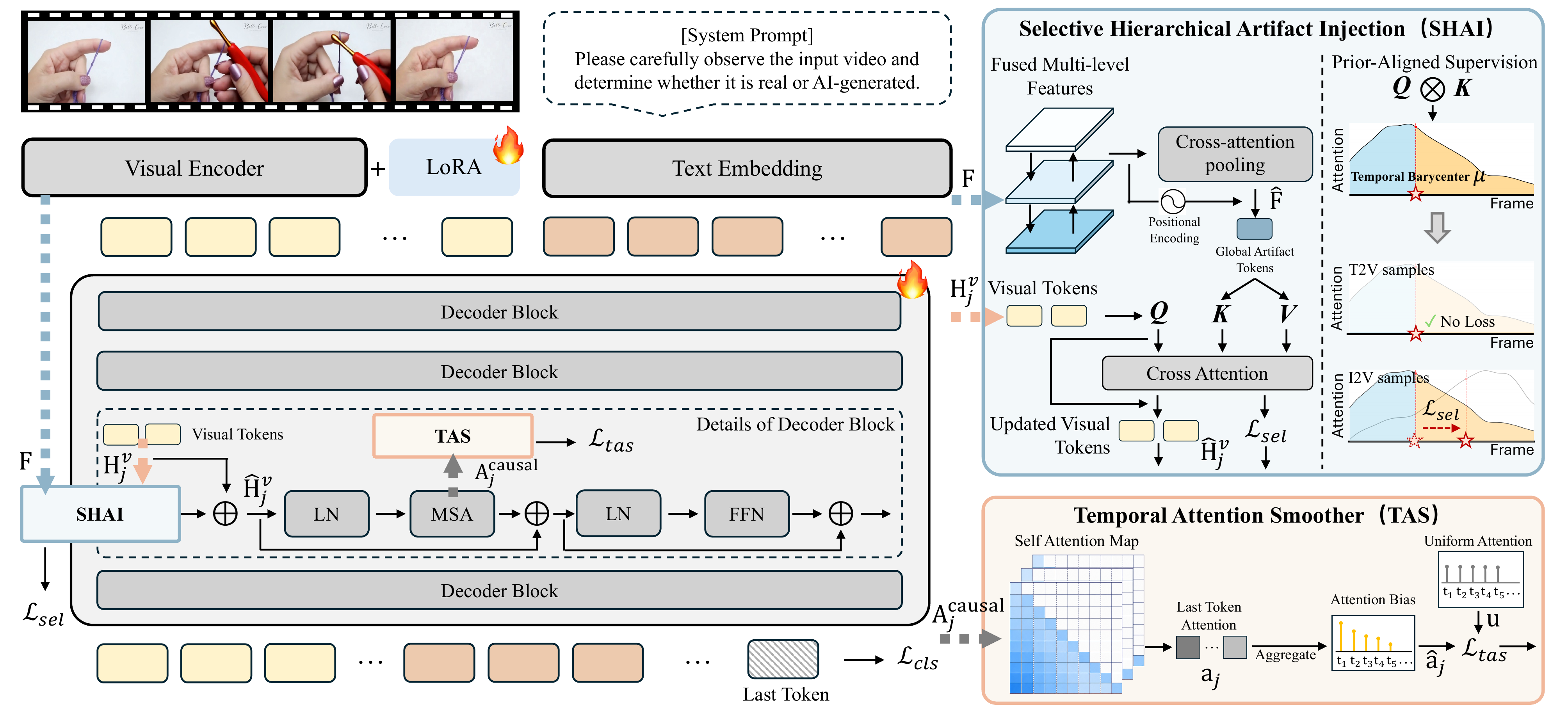}
    \vspace{-0.3em}
    \caption{\textbf{The overall framework of BiTRA.} At the extrinsic level, Selective Hierarchical Artifact Injection builds a cross-attention pathway for global artifact access under a temporal-artifact prior. At the intrinsic level, Temporal Attention Smoother mitigates the temporal attention bias.}
    \label{fig:framework}
\end{figure}

The overall pipeline of our proposed \textbf{Bi-level Temporal Re-Alignment (BiTRA)} is illustrated in Fig.~\ref{fig:framework}, designed to address \textbf{Temporal Artifact-Attention Misalignment} through complementary extrinsic and intrinsic re-alignment. At the extrinsic level, \textbf{Selective Hierarchical Artifact Injection (SHAI)} establishes an additional cross-attention pathway for global forgery information access, leveraging a temporal-artifact prior for discriminative information selection. At the intrinsic level, \textbf{Temporal Attention Smoother (TAS)} is guided by the Kullback-Leibler margin loss to mitigate the excessive temporal attention bias inherent in the LLM decoder. By integrating extrinsic- and intrinsic-level adjustments within a unified architecture, BiTRA learns to concentrate on the most discriminative representations.

\subsection{Preliminaries}
Given a text prompt $c$ and a real initial image $I_{0}$, a synthetic video with $T$ frames $\hat{V}=\{x_t\}_{t=0}^{T-1}$ can be formulated as
\begin{equation}
\hat{V}^{\mathrm{T2V}} \sim G_{\theta}(z, c),\; z \sim \mathcal{N}(0, \mathbf{I}); \;\; \hat{V}^{\mathrm{I2V}} \sim G_{\theta}(z, c, I_{0}),\; \text{s.t.}\ \hat{x}^{(0)} \approx I_0.
\end{equation}

Here, $\hat{V}^{\mathrm{T2V}}$ and $\hat{V}^{\mathrm{I2V}}$ are T2V and I2V samples, respectively. $G_{\theta}(\cdot)$ denotes the generative model and $z$ is a random noise vector sampled from a Gaussian distribution.

Concretely, for T2V, all frames are synthesized from pure noise under the same global text condition. As a result, forgery artifacts are typically distributed relatively uniformly throughout the video. In contrast, for I2V, the frames are additionally anchored by a real initial image $I_{0}$, which serves as a strong realistic conditioning signal in the early frames and gradually fades (Fig.~\ref{fig:key_observation}(b)).

However, causal self-attention in the LLM decoder is strongly biased toward early-frame visual tokens, attending much less to later frames, while the most discriminative forgery artifacts in I2V videos emerge toward later frames, leaving these crucial cues largely unattended (Fig.~\ref{fig:misalignment}(b)).

\subsection{Selective Hierarchical Artifact Injection (SHAI)}
To address this issue, a naive remedy is to replace causal attention over visual tokens with bidirectional attention.
While this alleviates the disparity between T2V and I2V, it breaks the native causal information flow and consequently degrades overall performance(Tab.~\ref{tab:supp_attention_variants} in the appendix). 
Based on these observations, we further propose an adaptive extrinsic injection for global forgery information access and leverage the temporal artifact prior to guide discriminative information selection.

\paragraph{Hierarchical Forgery Abstraction.}

To capture visual forgery cues at both low and semantic levels for complementary representations~\citep{raghu2021vision}, we select a subset $\mathcal{S}_{1}=\{\ell_i\}_{i=1}^{L_{1}}$ from all Vision Transformer (ViT) layers, and extract features $\mathbf{F}_i\in\mathbb{R}^{B\times T\times N\times d}$ from the $i$-th level, where $B$ is the batch size, ${L_{1}}$ is the number of ViT extraction layers, $T$ denotes the number of input video frames, $N$ and $d$ denote the number of visual tokens per frame and their dimension, respectively. Then, based on the multi-level features, a bottom-up fusion can be formulated as
\begin{equation}
\mathbf{F}_{i+1} = \mathbf{F}_{i+1} + \Phi \left( \mathbf{F}_{i} \right), \quad \Phi \left( \mathbf{x} \right) = \mathbf{W}_{2}\, \mathrm{GELU}\!\left( \mathbf{W}_{1}\, \mathrm{LN}(\mathbf{x}) \right),
\end{equation}

where $\Phi \left( \cdot \right)$ denotes a lightweight bottleneck adapter for cross-level feature transformation with two learnable projectors $\mathbf{W}_{1}$ and $\mathbf{W}_{2}$, $\mathrm{GELU}(\cdot)$ is the activation function, and $\mathrm{LN}(\cdot)$ is the layer-normalization operation. Similarly, a top-down fusion can be defined in the same manner. Such a bidirectional fusion not only  enriches shallow features with high-level semantics, but also feeds fine-grained artifact cues back into deeper representations, which is crucial for AIGV detection~\citep{lin2017feature,zhao2021multi,chen2022adaptformer}.

In addition, for the fused visual features $f_{i}^{t}\in\mathbb{R}^{B\times N\times d}$ of the $t$-th frame at the $i$-th visual level, we compress the number of tokens and incorporate position embeddings:
\begin{equation}
\widehat{{f}}_{i}^{t}
=
\mathbf{W}_{3}
\left[
\mathrm{Pool}
\left(
\mathrm{LN}
\left(
{f}_{i}^{t}
\right)
\right)
+
\mathbf{E}_{pos}^{t}
+
\mathbf{E}_{pos}^{i}
\right],
\end{equation}
where $\mathbf{W}_{3}$ is a learnable projector, $\mathrm{Pool}(\cdot)$ denotes the pooling operation, $\mathbf{E}_{pos}^{t}$ and $\mathbf{E}_{pos}^{i}$ are the temporal and depth position embeddings, respectively. Subsequently, we gather $\widehat{{f}}_{i}^{t}$ over all frames and levels into global artifact tokens $\widehat{\mathbf{F}}\in
\mathbb{R}^{B\times(TL_1)\times d'}$.

\paragraph{Global Artifact Injection.}

With the fused global artifact tokens, we introduce an additional cross-attention pathway in the LLM decoder for global forgery information access.
Specifically, we select $\mathcal{S}_{2}=\{\ell_j\}_{j=1}^{L_{2}}$ from LLM layers and extract visual hidden states $\mathbf{H}_{j}^{v}$ from the $j$-th level, serving as query to grasp forgery cues from global artifact tokens $\widehat{{\textbf{F}}}$:
\begin{equation}
\label{eq:query_gai}
\mathbf{A}_{j}^{v} = \mathrm{MSA}(\mathbf{H}_{j}^{v}, \widehat{{\mathbf{F}}}, \widehat{{\mathbf{F}}}), \quad \widehat{\mathbf{H}}_{j}^{v} = \mathbf{H}_{j}^{v} + \mathbf{A}_{j}^{v},
\end{equation}
where $\mathrm{MSA(\cdot)}$ denotes the multi-head self attention operation, $\widehat{{\mathbf{F}}}$ serves as both the key and value, and ${L_{2}}$ is the number of LLM injection layers. The residual update is applied only to visual tokens, with the structure and masking scheme of the native causal self-attention unchanged.
Different from existing position-wise injection mechanisms, such as DeepStack~\citep{Qwen3-VL} and Deep Residual Injection~\citep{lin2026deep}, which only enlarge the representation capacity of the LLM decoder (Tab.~\ref{tab:supp_shai_operations}b in the appendix), our cross-attention-based injection allows each visual token to adaptively retrieve relevant cues based on its own query to mitigate the attention bias.

\paragraph{Prior-Aligned Supervision.}

To further enhance compatibility across generation paradigms, we supervise the selection of information for injection using prior knowledge of paradigm-dependent artifact distributions. As shown in Fig.~\ref{fig:key_observation}(b), T2V videos exhibit relatively uniform frame-wise fake probabilities over time, whereas I2V videos contain weaker forgery signals in early frames that progressively intensify toward later ones. Based on this temporal prior, we explicitly supervise the artifact-injection process for I2V samples, enabling the cross-attention module to adaptively select more discriminative forgery cues for injection.

Concretely, we reshape the cross-attention map at the $j$-th selected LLM layer along the temporal and visual-level dimensions to obtain
$\mathbf{A}_{j}^{v} \in \mathbb{R}^{B \times T \times N' \times L_{1}}$,
where $N'$ denotes the number of visual token queries in the LLM decoder. We then aggregate the attention weights over visual queries and visual levels to obtain the frame-wise injection distribution:
\begin{equation}
p_{j}^{v}
=
\frac{1}{N'L_{1}}
\sum_{n=1}^{N'}
\sum_{i=1}^{L_{1}}
\mathbf{A}_{j}^{v}.
\end{equation}

Here, $p_{j}^{v} \in \mathbb{R}^{B \times T}$ quantifies the amount of artifact information retrieved from each frame at the $j$-th injection layer. After normalizing $p_{j}^{v}$ over the temporal dimension, we assign each frame $t$ a normalized temporal coordinate $\tau_t$ and compute the temporal barycenter $\mu_{j}$ of the distribution:
\begin{equation}
\tau_t
=
\frac{t}{T-1},
\qquad
\mu_{j}
=
\sum_{t=0}^{T-1}
p_{j}^{v}
\tau_t.
\end{equation}

The larger $\mu_j$ is, the more injection weight is assigned to later frames, where I2V forgery cues are generally more pronounced. Accordingly, for I2V samples, we define the temporal selection loss of the cross-attention pathway as
\begin{equation}
\mathcal{L}_{\mathrm{sel}}
=
\frac{1}{L_{2}}
\sum_{j=1}^{L_{2}}
\left[
m-\mu_{j}
\right]_{+}^{2}.
\end{equation}

Here, $[\cdot]_{+}=\max\{0,\cdot\}$ and $m\in[0,1]$ denotes the temporal margin. When $\mu_j<m$, the loss encourages the injection distribution to shift toward later temporal positions. Once $\mu_j\geq m$, no additional penalty is imposed. This prior supervision guides cross-attention selection for I2V samples toward middle-to-late frames, thereby enhancing the utilization of late-frame artifact information.

\subsection{Temporal Attention Smoother (TAS)}

SHAI addresses \textbf{Temporal Artifact-Attention Misalignment} from the artifact side by establishing an additional cross-attention pathway for global forgery information access. We further introduce \textbf{Temporal Attention Smoother (TAS)} to mitigate excessive temporal attention bias in the LLM decoder at the intrinsic level.

At the $j$-th LLM injection layer, we constrain the causal-attention weights from the last token used for prediction. Let
$\mathbf{A}_{j}^{\mathrm{causal}}
\in
\mathbb{R}^{B\times M\times M}$
denote the native self-attention map of causal attention, where $M$ is the overall sequence length. We extract the attention of the last hidden state $\mathbf{a}_{j} \in \mathbb{R}^{B\times (TN')}$ over all visual tokens, and aggregate it within each frame to obtain a normalized per-frame distribution $\mathbf{\widehat{a}}_{j} \in \mathbb{R}^{B\times T}$.

To avoid over-constraining the native attention pattern, TAS adopts a margin-based smoothing loss for all samples:
\begin{equation}
\mathcal{L}_{\mathrm{tas}}
=
\frac{1}{L_{2}}
\sum_{j=1}^{L_{2}}
\left[
\frac{
D_{\mathrm{KL}}
\left(
\mathbf{\widehat{a}}_{j}
\|
\mathbf{u}
\right)
}{
\log T
}
-
\delta
\right]_{+},
\end{equation}
where $\mathbf{u}=(1/T,\ldots,1/T)$ denotes the uniform reference distribution and $\delta$ denotes the smoothing margin. The normalized KL divergence measures the deviation from uniform temporal allocation, with $\log T$ as its theoretical upper bound. The constraint is activated only when this deviation exceeds the margin, allowing moderate non-uniformity while suppressing excessive concentration.

\subsection{Overall Loss}
The overall training objective is
\begin{equation}
\mathcal{L}
=
\mathcal{L}_{\mathrm{cls}}
+
\lambda_{\mathrm{sel}}
\mathcal{L}_{\mathrm{sel}}
+
\lambda_{\mathrm{tas}}
\mathcal{L}_{\mathrm{tas}},
\end{equation}
where $\mathcal{L}_{\mathrm{cls}}$ is the cross-entropy loss applied to the last-layer hidden state of the final token in the LLM, $\lambda_{\mathrm{sel}}$ and $\lambda_{\mathrm{tas}}$ are hyper-parameters to balance the regularization objectives. These two regularizers operate in complementary attention spaces: $\mathcal{L}_{\mathrm{sel}}$ guides temporal information selection in the additional cross-attention pathway of SHAI, whereas $\mathcal{L}_{\mathrm{tas}}$ controls temporal concentration in the native causal attention.

\section{Experiments}

\subsection{Datasets and Evaluation Metrics}

Strictly following previous work~\citep{chen2026demamba,wen2025busterx++,li2026skyra,zhang2026physics,interno2026ai,zheng2025d3}, we evaluate our method on three popular AIGV detection benchmarks under their official splits and protocols. For \textbf{ViF-Bench}~\citep{li2026skyra}, we conduct evaluations by training the models on the training split with $16$ frames per video and testing them on both T2V and I2V test splits. For \textbf{GenVideo}~\citep{chen2026demamba}, we conduct a complementary evaluation across diverse video generators, using its official splits and $8$ frames per video. For \textbf{GenBuster}~\citep{wen2025busterx} and \textbf{GenBuster++}~\citep{wen2025busterx++}, we train the model on GenBuster and evaluate it on the in-distribution (ID) GenBuster test set as well as the out-of-distribution (OOD) GenBuster++ test set. For fair comparison with other work~\citep{li2026skyra,tanvideoveritas,wen2025busterx++,li2026preserving,feng2026cocovideo,chen2026demamba,zheng2025d3,ben2026training,interno2026ai,zhang2026physics}, both \textbf{Balanced Accuracy (bAcc)}, \textbf{Recall}, and \textbf{F1 score} are reported under threshold $0.5$.

\subsection{Implementation Details}

Following the pre-processing pipeline of Skyra~\citep{li2026skyra}, we utilize Qwen3-VL-Embedding-2B~\citep{li2026qwen3} as our default backbone based on PyTorch and Transformer. We adapt the visual encoder using LoRA ($r=16$, $\alpha=32$) and fully fine-tune the LLM as our baseline, with the fixed learning rates of $1e-4$ and $2e-5$, respectively. SHAI extracts features from visual layers $\mathcal{S}_{1}=\{6,12,18,24\}$, and both $\mathcal{L}_{\mathrm{sel}}$ and $\mathcal{L}_{\mathrm{tas}}$ are performed at LLM layers $\mathcal{S}_{2}=\{7,14,21,28\}$. We set $m=0.5$, $\delta=0.04$, and $\lambda_{\mathrm{sel}}=\lambda_{\mathrm{tas}}=0.1$. We use AdamW~\citep{loshchilov2017decoupled} with batch size of $64$, for $10$ epochs on ViF-Bench and $5$ epochs on other datasets. For compared methods, we report results from their original papers when available, and otherwise reproduce them using official codes; for MLLM-based baselines, officially released checkpoints are further fine-tuned on the corresponding benchmark training split when not originally trained on it.

\subsection{Experimental Results}

\begin{table}[t]
\centering
\caption{
Balanced accuracy (\%) comparison of BiTRA and competing detectors on ViF-Bench~\citep{li2026skyra} under T2V and I2V evaluation. The best and second-best results are in bold and underlined.
}
\label{tab:main_results}
\vspace{0.4em}

\setlength{\tabcolsep}{1.5pt}
\setlength{\arrayrulewidth}{0.45pt}
\renewcommand{\arraystretch}{1.05}

\resizebox{\textwidth}{!}{%
\begin{tabular}{@{}
    >{\raggedright\arraybackslash\footnotesize}p{3.0cm}|
    *{12}{>{\centering\arraybackslash}p{1.15cm}}|
    *{7}{>{\centering\arraybackslash}p{1.15cm}}|
    >{\centering\arraybackslash}p{0.8cm}
@{}}
\toprule[1.2pt]

\multirow[c]{3}{*}{Method}
&
\multicolumn{12}{c|}{T2V Evaluation}
&
\multicolumn{7}{c|}{I2V Evaluation}
&
\multirow[c]{3}{*}{Avg.}
\\

\cline{2-13}
\cline{14-20}

& {\footnotesize\mbox{Wan2.1}}
& {\footnotesize\mbox{CogV}}
& {\footnotesize\mbox{Wan2.2}}
& {\footnotesize\mbox{Hunyuan}}
& {\footnotesize\mbox{Wan2.2}}
& {\footnotesize\mbox{SkyReels}}
& {\footnotesize\mbox{LTX-Video}}
& {\footnotesize\mbox{Hailuo}}
& {\footnotesize\mbox{Pika}}
& {\footnotesize\mbox{PixVerse}}
& {\footnotesize\mbox{Kling}}
& {\footnotesize\mbox{Sora}}
& {\footnotesize\mbox{Wan2.2}}
& {\footnotesize\mbox{Hunyuan}}
& {\footnotesize\mbox{VACE}}
& {\footnotesize\mbox{Wan2.2}}
& {\footnotesize\mbox{SkyReels}}
& {\footnotesize\mbox{LTX-Video}}
& {\footnotesize\mbox{Gen4}}
&
\\[-0.2em]

& {\footnotesize\mbox{-1.3B}}
& {\footnotesize\mbox{-X1.5}}
& {\footnotesize\mbox{-5B}}
& {\footnotesize\mbox{Video}}
& {\footnotesize\mbox{-14B}}
& {\footnotesize\mbox{-V2}}
& {\footnotesize\mbox{-13B}}
& {\footnotesize\mbox{-V2}}
& {\footnotesize\mbox{-V2}}
& {\footnotesize\mbox{-V4-5}}
& {\footnotesize\mbox{-V1}}
& {\footnotesize\mbox{-V2}}
& {\footnotesize\mbox{-5B}}
& {\footnotesize\mbox{Video}}
& {\footnotesize\mbox{-1.3B}}
& {\footnotesize\mbox{-14B}}
& {\footnotesize\mbox{-V2}}
& {\footnotesize\mbox{-13B}}
& {\footnotesize\mbox{-Turbo}}
&
\\

\midrule[0.8pt]

NSG-VD {\scriptsize (NIPS'25)}
& 50.0 & 49.4 & 50.3 & 50.3 & 50.0 & 49.7
& 49.1 & 50.4 & 48.3 & 48.7 & 49.3 & 49.7
& 49.7 & 49.7 & 50.0 & 49.4 & 49.1 & 50.0 & 50.5
& 49.7 \\

ReStraV {\scriptsize (NIPS'25)}
& 43.3 & 54.0 & 37.3 & 53.8 & 41.0 & 56.8
& 37.2 & 57.0 & 58.6 & 40.2 & 46.6 & 47.8
& 38.0 & 55.8 & 49.5 & 47.8 & 55.8 & 45.8 & 55.2
& 48.5 \\

STALL {\scriptsize (CVPR'26)}
& 58.3 & 62.0 & 55.3 & 58.8 & 64.5 & 63.5
& 69.6 & 63.7 & 60.2 & 70.8 & 66.5 & 61.0
& 47.3 & 52.8 & 51.5 & 48.5 & 50.0 & 51.0 & 53.3
& 58.3 \\

D3 {\scriptsize (ICCV'25)}
& 48.5 & 50.9 & 49.7 & 49.2 & 43.9 & 34.7
& 33.7 & 42.8 & 55.0 & 39.3 & 33.0 & 47.0
& 54.6 & 46.7 & 51.2 & 52.5 & 45.5 & 47.2 & 49.8
& 46.1 \\

\midrule[0.8pt]

DeMamba {\scriptsize (arXiv'24)}
& 65.5 & 65.8 & 65.8 & 65.9 & 65.8 & 65.8
& 64.1 & 64.2 & 66.9 & 66.8 & 67.0 & 63.7
& 60.0 & 60.3 & 61.8 & 61.8 & 64.0 & 64.1 & 62.5
& 64.3 \\

CoCoDetect {\scriptsize (CVPR'26)}
& 82.5 & 82.2 & 82.8 & 83.3 & 83.1 & 82.8
& 80.9 & 84.2 & 86.0 & 85.3 & 86.8 & 81.8
& 81.9 & 82.5 & 59.2 & 82.2 & \underline{81.8} & 82.5 & 86.5
& 82.0 \\

AIGVDetect {\scriptsize (ICLR'26)}
& 85.9 & 85.6 & 85.0 & 85.2 & 85.6 & 85.9
& 84.4 & 87.9 & 87.3 & 87.3 & 88.6 & 62.5
& 75.5 & 77.0 & 54.9 & 72.7 & 76.9 & 82.5 & \underline{87.4}
& 80.9 \\

\midrule[0.8pt]

BusterX++ {\scriptsize (arXiv'25)}
& 81.9 & 81.9 & 81.6 & 81.8 & 81.9 & 81.9
& 81.9 & 83.5 & 84.0 & 84.3 & 85.7 & 76.7
& 80.7 & 81.3 & 61.0 & 78.5 & 80.3 & 81.9 & 86.5
& 80.9 \\

VideoVeritas {\scriptsize (ICML'26)}
& 85.9 & 85.0 & 85.3 & 84.9 & 85.9 & 86.2
& 85.9 & 87.1 & 87.7 & 87.3 & 88.6 & 67.6
& 79.5 & 85.3 & 58.9 & 78.5 & 80.9 & 83.4 & 86.9
& 82.7 \\

Skyra {\scriptsize (CVPR'26)}
& \underline{97.0} & \underline{96.4} & \underline{92.1}
& \underline{94.8} & \underline{96.4} & \underline{95.8}
& \underline{95.9} & \underline{96.0} & \underline{96.4}
& \underline{96.1} & \underline{94.7} & \underline{91.0}
& \underline{87.6} & \underline{93.6} & \underline{79.1}
& \underline{84.6} & 79.0 & \underline{83.7} & 79.5
& \underline{91.0} \\

\rowcolor{bitragray}
\textbf{BiTRA (Ours)}
& \textbf{99.1} & \textbf{99.1} & \textbf{99.1}
& \textbf{99.1} & \textbf{99.1} & \textbf{99.1}
& \textbf{99.1} & \textbf{98.9} & \textbf{99.0}
& \textbf{99.0} & \textbf{98.9} & \textbf{98.3}
& \textbf{99.1} & \textbf{99.1} & \textbf{86.2}
& \textbf{99.1} & \textbf{99.1} & \textbf{99.1}
& \textbf{99.1}
& \textbf{98.3} \\

\bottomrule[1.2pt]
\end{tabular}%
}

\end{table}

\begin{table}[t]
\centering
\begin{minipage}[b]{0.47\linewidth}
\centering
\caption{Average performance (\%) of BiTRA and competing detectors on GenVideo~\citep{chen2026demamba}, averaged over the ten video generators covered by its official test split, following the official evaluation protocols.}

\label{tab:genvideo_results}
\vspace{0.4em}
{\small
\setlength{\tabcolsep}{6.15pt}
\renewcommand{\arraystretch}{1.05}
\begin{tabular}[b]{lccc}
\toprule[1.2pt]
Method & bAcc & Recall & F1 \\
\midrule[0.8pt]

NSG-VD {\scriptsize (NIPS'25)}
& 91.5
& 88.0
& 90.9 \\

ReStraV {\scriptsize (NIPS'25)}
& 70.4
& 75.5
& 70.8 \\

STALL {\scriptsize (CVPR'26)}
& 77.8
& 79.3
& 77.9 \\

D3 {\scriptsize (ICCV'25)}
& 78.5
& 71.4
& 76.8 \\

DeMamba {\scriptsize (arXiv'24)}
& 90.5
& 94.3
& 90.8 \\

CoCoDetect {\scriptsize (CVPR'26)}
& 86.5
& 96.9
& 87.8 \\

AIGVDetect {\scriptsize (ICLR'26)}
& \underline{95.4}
& 91.2
& 90.6 \\

BusterX++ {\scriptsize (arXiv'25)}
& 93.7
& 97.9
& \underline{93.3} \\

VideoVeritas {\scriptsize (ICML'26)}
& 82.9
& \textbf{99.3}
& 82.9 \\

Skyra {\scriptsize (CVPR'26)}
& 91.0
& 87.8
& 90.3 \\

\midrule[0.8pt]
\rowcolor{bitragray}
\textbf{BiTRA (Ours)}
& \textbf{97.7}
& \underline{98.2}
& \textbf{97.7} \\

\bottomrule[1.2pt]
\end{tabular}
}
\end{minipage}\hfill
\begin{minipage}[b]{0.47\linewidth}
\centering
\caption{Balanced accuracy (\%) of BiTRA and competing detectors on the GenBuster (ID)~\citep{wen2025busterx} and GenBuster++ (OOD)~\citep{wen2025busterx++} test sets.}

\label{tab:genbuster_acc}
\vspace{0.4em}
{\small
\setlength{\tabcolsep}{6.15pt}
\renewcommand{\arraystretch}{1.05}
\begin{tabular}[b]{lccc}
\toprule[1.2pt]

Method & ID & OOD & Avg. \\

\midrule[0.8pt]

NSG-VD {\scriptsize (NIPS'25)}
& 61.4
& 53.3
& 57.3 \\

ReStraV {\scriptsize (NIPS'25)}
& 58.6
& 54.5
& 56.5 \\

STALL {\scriptsize (CVPR'26)}
& 69.5
& 72.3
& 70.9 \\

D3 {\scriptsize (ICCV'25)}
& 60.3
& 50.5
& 55.4 \\

DeMamba {\scriptsize (arXiv'24)}
& 91.2
& \underline{86.1}
& \underline{88.7} \\

CoCoDetect {\scriptsize (CVPR'26)}
& \underline{94.4}
& 50.0
& 72.2 \\

AIGVDetect {\scriptsize (ICLR'26)}
& 84.3
& 69.6
& 76.9 \\

BusterX++ {\scriptsize (arXiv'25)}
& 79.2
& 81.7
& 80.4 \\

Skyra {\scriptsize (CVPR'26)}
& 89.1
& 84.1
& 86.6 \\

\rowcolor{bitragray}
\textbf{BiTRA (Ours)}
& \textbf{94.9}
& \textbf{89.8}
& \textbf{92.3} \\

\midrule[0.8pt]

VideoVeritas$^{*}$ {\scriptsize (ICML'26)}
& \underline{95.7}
& \underline{91.4}
& \underline{93.6} \\

\rowcolor{bitragray}
\textbf{BiTRA$^{*}$ (Ours)}
& \textbf{98.0}
& \textbf{94.3}
& \textbf{96.1} \\

\bottomrule[1.2pt]
\end{tabular}
}
\end{minipage}
\end{table}
\textbf{Comparison with competitive detectors.}
We compare BiTRA with state-of-the-art AIGV detectors on three benchmarks. \textbf{On ViF-Bench}, BiTRA surpasses Skyra~\citep{li2026skyra} by +7.3\% in average bAcc, achieving the best performance on both T2V and I2V evaluations (Tab.~\ref{tab:main_results}).
\textbf{On GenVideo}, compared to AIGVDetect~\citep{li2026preserving} which utilizes ViT from Qwen2.5-VL for classification, BiTRA achieves the best average bAcc of 97.7\% across ten generators, with a gain of +2.3\% (Tab.~\ref{tab:genvideo_results}).
\textbf{On GenBuster and GenBuster++}, BiTRA trained solely on the GenBuster training set achieves bAcc performance of 94.9\% and 89.8\% on the ID and OOD test sets, respectively, yielding the best average of 92.3\%. Notably, it outperforms the second-best DeMamba~\citep{chen2026demamba} by +3.7\% on GenBuster++, demonstrating superior OOD generalization without auxiliary data. For fair comparison with VideoVeritas~\citep{tanvideoveritas}, BiTRA$^{*}$ incorporates the same additional training data and improves the ID and OOD results to 98.0\% and 94.3\%, respectively, achieving the best average bAcc of 96.1\% and surpassing VideoVeritas$^{*}$ by +2.5\% (Tab.~\ref{tab:genbuster_acc}).

\subsection{Ablation Studies}
\label{sec:ablation}

\begin{table}[t]
\centering
\begin{minipage}[b]{0.466\linewidth}
\centering
\caption{
Ablation studies on Selective Hierarchical Artifact Injection and Temporal Attention Smoother, reported in bAcc (\%).
}
\label{tab:component_ablation}
\vspace{0.4em}
{\small
\setlength{\tabcolsep}{2.5pt}
\renewcommand{\arraystretch}{1.10}
\begin{tabular}[b]{cc|*{3}{c}
}
\toprule[1.2pt]

SHAI
& TAS
& T2V
& I2V
& Overall
\\

\midrule[0.8pt]

$\times$
& $\times$
& 92.3\mypm{+0.0}
& 84.0\mypm{+0.0}
& 89.2\mypm{+0.0}
\\

$\checkmark$
& $\times$
& 97.0\mypm{+4.7}
& 92.9\mypm{+8.9}
& 95.5\mypm{+6.3}
\\

$\times$
& $\checkmark$
& 94.1\mypm{+1.8}
& 88.4\mypm{+4.4}
& 92.0\mypm{+2.8}
\\

\rowcolor{bitragray}
$\checkmark$
& $\checkmark$
& \textbf{99.0}\mypm{+6.7}
& \textbf{97.2}\mypm{+13.2}
& \textbf{98.3}\mypm{+9.1}
\\

\bottomrule[1.2pt]
\end{tabular}
}
\end{minipage}\hfill
\begin{minipage}[b]{0.496\linewidth}
\centering
\caption{
Ablation studies on the individual components of Selective Hierarchical Artifact Injection, in bAcc (\%).
}
\label{tab:shai_ablation}
\vspace{0.4em}
{\small
\setlength{\tabcolsep}{2.5pt}
\renewcommand{\arraystretch}{1.10}
\begin{tabular}[b]{ccc|*{3}{c}
}
\toprule[1.2pt]

GAI
& HFA
& $\mathcal{L}_{\mathrm{sel}}$
& T2V
& I2V
& Overall
\\

\midrule[0.8pt]

$\times$
& $\times$
& $\times$
& 94.1\mypm{+0.0}
& 88.4\mypm{+0.0}
& 92.0\mypm{+0.0}
\\

$\checkmark$
& $\times$
& $\times$
& 95.3\mypm{+1.2}
& 91.9\mypm{+3.5}
& 94.1\mypm{+2.1}
\\

$\checkmark$
& $\checkmark$
& $\times$
& 98.5\mypm{+4.4}
& 94.5\mypm{+6.1}
& 97.0\mypm{+5.0}
\\

\rowcolor{bitragray}
$\checkmark$
& $\checkmark$
& $\checkmark$
& \textbf{99.0}\mypm{+4.9}
& \textbf{97.2}\mypm{+8.8}
& \textbf{98.3}\mypm{+6.3}
\\

\bottomrule[1.2pt]
\end{tabular}
}
\end{minipage}
\end{table}

\paragraph{The Impact of Main Components in BiTRA.}
In Tab.~\ref{tab:component_ablation}, we first ablate Selective Hierarchical Artifact Injection (SHAI). We can see that the additional cross-attention injection with forgery-artifact prior can bring +6.3\% and +8.9\% improvement on overall and I2V bACC, respectively. 
Such gains also validate the necessity of SHAI at the extrinsic level. 
Moreover, Temporal Attention Smoother (TAS) can also improve 2.8\% average bAcc, further mitigating the excessive temporal attention bias in the LLM decoder at the intrinsic level. 
Finally, the performance gap between T2V and I2V shrinks from 8.3\% to 1.8\%, demonstrating the complementarity of the two components in alleviating Temporal Artifact-Attention Misalignment.

\paragraph{The Impact of components in Selective Hierarchical Artifact Injection.}
In Tab.~\ref{tab:shai_ablation}, we ablate the effectiveness of components in SHAI. First, Global Artifact Injection (GAI) improves the overall bACC from 92.0\% to 94.1\% by providing adaptive access to global artifact information. Subsequently, Hierarchical Forgery Abstraction (HFA) further gives a gain of +2.9\% by integrating complementary forensic cues across multiple ViT depths. Lastly, Prior-Aligned Supervision with $\mathcal{L}_{\mathrm{sel}}$ achieves 98.3\% overall bAcc, with I2V improving from 94.5\% to 97.2\%, validating the benefit of aligning the temporal allocation of injected artifact information with the temporal evolution of I2V forgery cues. 

\begin{table}[t]
\centering
\caption{
Compatibility of BiTRA with NTP-based and embedding-based multimodal foundation models on ViF-Bench. All results are reported in bACC (\%).
}
\label{tab:backbone_generalization}
\vspace{0.4em}
{\small
\setlength{\tabcolsep}{4.5pt}
\renewcommand{\arraystretch}{1.12}
\begin{tabular}{@{}lc|*{3}{c}|*{3}{c}@{}}
\toprule[1.2pt]

\multirow{2}{*}{Backbone}
& \multirow{2}{*}{Type}
& \multicolumn{3}{c|}{Baseline}
& \multicolumn{3}{c}{\textbf{+ BiTRA (Ours)}}
\\
\cmidrule(lr){3-5}\cmidrule(lr){6-8}

& & T2V & I2V & Overall
& T2V & I2V & Overall
\\

\midrule[0.8pt]

LLaVA-0.5B
& \multirow{2}{*}{NTP}
& 84.9 & 79.1 & 82.8
& \textbf{89.8}\mypm{+4.9} & \textbf{82.7}\mypm{+3.6} & \textbf{87.2}\mypm{+4.4}
\\

InternVL-2B
&
& 86.4 & 79.9 & 84.0
& \textbf{91.7}\mypm{+5.3} & \textbf{85.5}\mypm{+5.6} & \textbf{89.4}\mypm{+5.4}
\\

\midrule

Qwen2.5-VL-Emb-7B
& \multirow{3}{*}{Emb.}
& 94.5 & 85.6 & 91.2
& \textbf{98.0}\mypm{+3.5} & \textbf{92.4}\mypm{+6.8} & \textbf{95.9}\mypm{+4.7}
\\

Qwen3-VL-Emb-2B
&
& 92.3 & 84.0 & 89.2
& \textbf{99.0}\mypm{+6.7} & \textbf{97.2}\mypm{+13.2} & \textbf{98.3}\mypm{+9.1}
\\

Qwen3-VL-Emb-8B
&
& 92.9 & 83.1 & 88.7
& \textbf{97.7}\mypm{+4.8} & \textbf{94.3}\mypm{+11.2} & \textbf{96.5}\mypm{+7.8}
\\

\bottomrule[1.2pt]
\end{tabular}
}
\end{table}

\paragraph{Compatibility with other multi-modal foundation models.}
In Tab.~\ref{tab:backbone_generalization}, we transfer our Bi-level Temporal ReAlignment (BiTRA) to other multi-modal backbones of both NTP-based~\citep{chen2023internvl,li2024llava} and embedding-based~\citep{li2026qwen3} paradigms. These results show that our method is compatible with various backbones, \eg, +5.4\% average bAcc with InternVL-2B and +7.8\% average bAcc with Qwen3-VL-Emb-8B compared to the baseline.

\begin{table}[t]
\centering
\begin{minipage}[b]{0.435\linewidth}
\centering
\frenchspacing
\caption{
Comparison with \mbox{attention-sink} mitigation methods on \mbox{ViF-Bench}; $(\cdot)$ \mbox{denotes} the gain over baseline.
}
\label{tab:sink_comparison}
\vspace{0.4em}
{\small
\setlength{\tabcolsep}{4pt}
\renewcommand{\arraystretch}{1.10}
\resizebox{\linewidth}{!}{%
\begin{tabular}[b]{@{}l*{3}{c}@{}}
\toprule[1.2pt]

Method
& bAcc
& Recall
& F1
\\

\midrule[0.8pt]

SoFA
& 83.7\mypm{-5.5}
& \underline{96.4}
& 85.4
\\

VAR
& \underline{90.0}\mypm{+0.8}
& 91.5
& \underline{89.7}
\\

HwRMSNorm
& 82.0\mypm{-7.2}
& 78.7
& 79.8
\\

\rowcolor{bitragray}
\textbf{BiTRA (Ours)}
& \textbf{98.3}\mypm{+9.1}
& \textbf{98.6}
& \textbf{98.2}
\\

\bottomrule[1.2pt]
\end{tabular}%
}
}
\end{minipage}\hfill
\begin{minipage}[b]{0.54\linewidth}
\centering
\caption{
Cross-paradigm bAcc (\%) on \mbox{AIGVDBench} \citep{ma2026your}. $^{\dagger}$ and $^{\ddagger}$ denote training exclusively on T2V and I2V fake samples.
}
\label{tab:cross_paradigm_generalization}
\vspace{0.4em}
{\small
\setlength{\tabcolsep}{2pt}
\renewcommand{\arraystretch}{1.10}
\resizebox{\linewidth}{!}{%
\begin{tabular}[b]{l|*{4}{c}
}
\toprule[1.2pt]

Method
& T2V
& I2V
& V2V
& Avg.
\\

\midrule[0.8pt]

Baseline$^{\dagger}$
& 95.9\mypm{+0.0}
& 78.5\mypm{+0.0}
& 73.8\mypm{+0.0}
& 82.7\mypm{+0.0}
\\

\rowcolor{bitragray}
\textbf{BiTRA}$^{\dagger}$
& \textbf{96.9\mypm{+1.0}}
& \textbf{81.1\mypm{+2.6}}
& \textbf{78.3\mypm{+4.5}}
& \textbf{85.4\mypm{+2.7}}
\\

\midrule[0.8pt]

Baseline$^{\ddagger}$
& 85.1\mypm{+0.0}
& 95.1\mypm{+0.0}
& 89.0\mypm{+0.0}
& 89.7\mypm{+0.0}
\\

\rowcolor{bitragray}
\textbf{BiTRA}$^{\ddagger}$
& \textbf{87.4\mypm{+2.3}}
& \textbf{95.5\mypm{+0.4}}
& \textbf{94.0\mypm{+5.0}}
& \textbf{92.3\mypm{+2.6}}
\\

\bottomrule[1.2pt]
\end{tabular}%
}
}
\end{minipage}
\end{table}

\paragraph{Comparison with general attention-sink mitigation methods.}
In Tab.~\ref{tab:sink_comparison}, we compare BiTRA with representative attention-sink mitigation methods, \ie, soft-bidirectional masking of SoFA~\citep{tian2025identifying}, visual-sink attention recycling of VAR~\citep{kang2025see}, and head-wise RMSNorm~\citep{listructural}.
These methods target general vision-language understanding, where evidence spreads over the whole input, so attention is flattened uniformly, blind to \emph{where} the evidence lies.
Among them, compared to our baseline, VAR yields only a marginal gain ($+0.8\%$ bAcc) in that sink-token recycling partially relieves early-frame dominance, yet it is spread uniformly rather than focusing on artifact-rich later frames. All three methods underperform BiTRA by $8.3\%$--$16.3\%$ bAcc, confirming that paradigm-conditioned forensic adaptation, rather than generic attention correction, constitutes the critical factor for temporal re-alignment.

\paragraph{Detailed ablations of proposed designs.}
We further ablate the detailed configurations of BiTRA in the appendix. \textbf{For Selective Hierarchical Artifact Injection}, bidirectional fusion performs better than unidirectional ones, and the cross-attention injection is better than injection strategies such as addition and concatenation. Supervision loss $\mathcal{L}_{\mathrm{sel}}$ with temporal barycenter is better than other variants such as ranking loss of APR~\citep{rios2021biasing}. \textbf{For Training Strategies}, jointly adapting the visual encoder and LLM performs best, with LoRA for the visual encoder and full fine-tuning for the LLM. \textbf{For Hyper-parameters}, both the number of ViT extraction layers $L_{1}$ and that of LLM injection layers $L_{2}$ are set to $4$, which performs best. In both cases, the layers are selected at uniform intervals.
\textbf{For Alternative Remedies}, modifying the causal attention mask or discarding early frames yields no consistent gain: the former disrupts the pretrained causal information flow, and the latter hurts real-video specificity by discarding leading I-frames (Tab.~\ref{tab:supp_frame_dropping} \& \ref{tab:supp_attention_variants} in the appendix).

\subsection{Further Analysis}

\begin{figure}[t]
    \centering
    \includegraphics[width=0.96\linewidth]{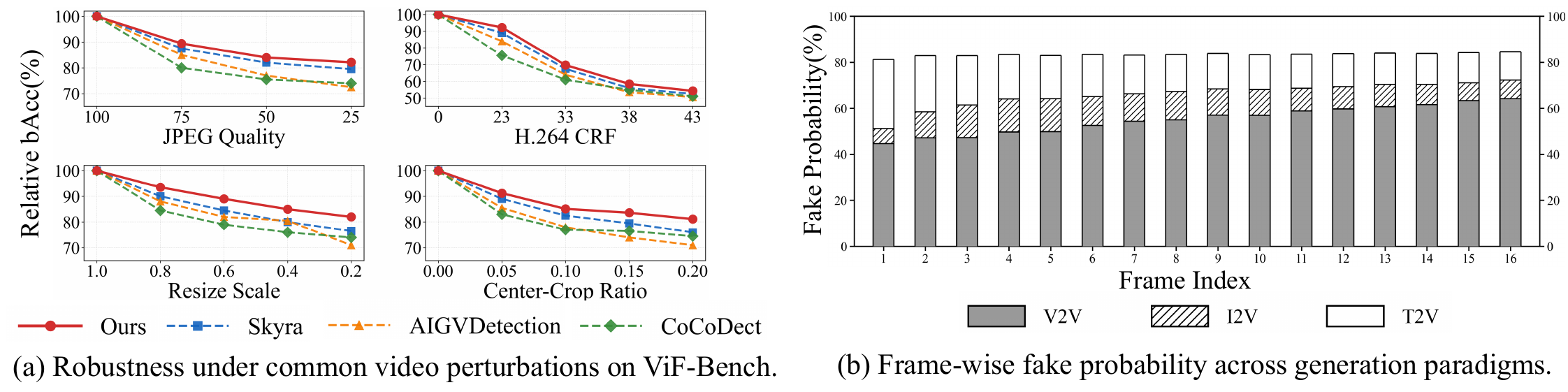}
    \vspace{-0.3em}
    \caption{
    (a) Robustness under common video perturbations on ViF-Bench, in Relative bAcc (\%).
    (b) Frame-wise fake probability across generation paradigms on AIGVDBench: T2V stays uniform, while I2V and V2V increase over time, with V2V lower than I2V.
    }
    \label{fig:v2v_analysis}
\end{figure}

\paragraph{Analysis of Video-to-Video (V2V) samples.}

We further extend the frame-wise artifact analysis to AIGVDBench~\citep{ma2026your}, which covers text-to-video (T2V), image-to-video (I2V), and video-to-video (V2V) generation.
Using the same set of SOTA AIGI detectors~\citep{yan2024orthogonal,chen2025dual}, we find that \textbf{T2V exhibits relatively uniform fake confidence over time, whereas both I2V and V2V show progressively increasing trends, with V2V maintaining lower overall probabilities than I2V}, as shown in Fig.~\ref{fig:v2v_analysis}(b). This suggests that the two visually conditioned paradigms, I2V and V2V, exhibit similar temporal artifact dynamics. V2V, however, shows weaker forgery signals because it inherits not only appearance but also motion and temporal structure from the source video, allowing it to preserve content and dynamics more faithfully despite the gradual accumulation of transformation errors and temporal drift.

In Tab.~\ref{tab:cross_paradigm_generalization}, consistent with these observations, \textbf{models trained on I2V generalize better to V2V than those trained on T2V, indicating that V2V shares more transferable forensic cues with I2V}. Moreover, \textbf{BiTRA consistently improves the performance of T2V, I2V, and V2V under both training settings, demonstrating its compatibility and generalization across paradigms}.

\paragraph{Analysis of Robustness.}

Following AIGVDetect~\citep{li2026preserving}, we further evaluate the robustness of our method under common video perturbations, including compression, downscaling, and center cropping. BiTRA consistently outperforms compared methods across all perturbation levels, showing stronger robustness for AIGV detection (Fig.~\ref{fig:v2v_analysis}(a)).

\begin{figure}[t]
    \centering
    \includegraphics[width=0.96\linewidth]{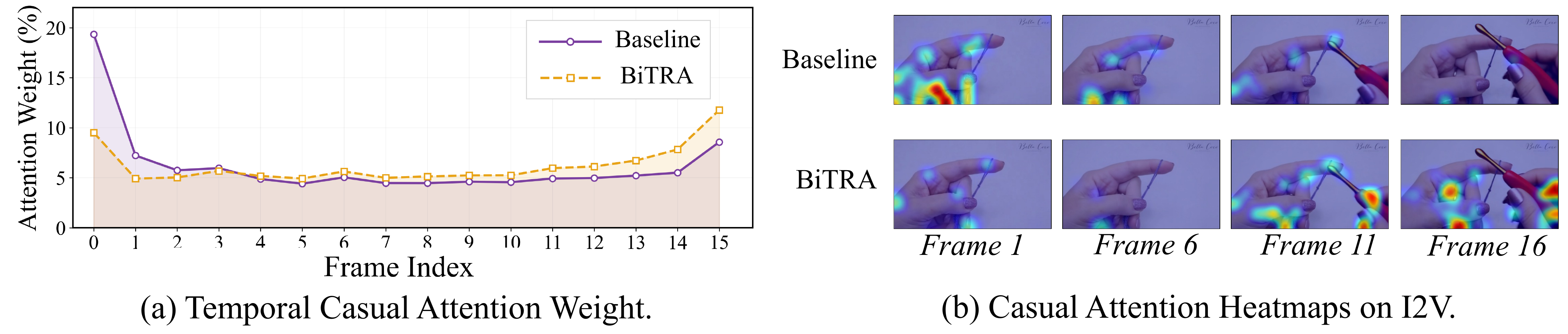}
    \vspace{-0.3em}
    \caption{
    Mitigation of temporal attention bias on I2V videos.
    (a) Frame-wise attention weights over $16$ frames: BiTRA suppresses the initial-frame dominance and yields a smoother distribution.
    (b) Attention heatmaps: BiTRA shifts attention toward later, artifact-rich frames.
    }
    \label{fig:attention_bias_mitigation}
\end{figure}

\paragraph{Visualization of the mitigated temporal causal attention bias.}
We first visualize the frame-wise causal attention distributions of all samples in Fig.~\ref{fig:attention_bias_mitigation}(a). The baseline concentrates heavily on the first frame (nearly 20\%) and rapidly decays thereafter, where forgery evidence is relatively weak. In contrast, BiTRA suppresses this initial spike (down to about 9.5\%) and progressively increases its attention toward the later frames, which contain stronger artifacts. Moreover, the attention heatmaps on I2V samples are illustrated in Fig.~\ref{fig:attention_bias_mitigation}(b). We can see that the baseline scatters its focus over early, artifact-poor regions, whereas BiTRA increasingly attends to the forged tool-hand regions in later frames (\eg, Frames $11$ and $16$). These results confirm that BiTRA mitigates the temporal attention bias and better re-aligns attention with the temporal evolution of forgery artifacts.

\section{Conclusion}
We reveal distinct temporal forgery dynamics across T2V and I2V and identify Temporal Artifact--Attention Misalignment between later-emerging I2V artifacts and early-biased causal attention as a key cause of degraded I2V performance. To address this issue, we propose Bi-level Temporal Re-Alignment (BiTRA), integrating Selective Hierarchical Artifact Injection (SHAI) for selective global artifact access and Temporal Attention Smoother (TAS) for mitigating temporal attention bias while preserving the native causal structure. Experiments on three benchmarks demonstrate state-of-the-art performance and improved cross-paradigm balance. Our analysis further extends to V2V, revealing that it shares I2V-like temporal artifact dynamics and likewise benefits from BiTRA.

\newpage

\subsection*{AI use statement}
In this work, we used generative AI tools only for minor language polishing and
grammar checking of the manuscript. We did not use generative AI tools for
research ideation, experimental design, data analysis, or the generation of
research results. All AI-assisted text has been reviewed and verified by the
authors. We take full responsibility for the final content of this work,
including all text, claims, and artifacts.

\subsection*{Ethics statement}
This work studies the detection of AI-generated videos, which contributes
positively to digital media forensics and the mitigation of misinformation. All
datasets used in this work are publicly available benchmarks, and no human
subjects or private personal data are involved. We foresee no direct negative
societal impact from this research.

\subsection*{Reproducibility statement}
We describe the datasets and evaluation metrics in the Datasets and Evaluation
Metrics subsection, and provide the full training configurations, including
backbones, optimizers, learning rates, and hyper-parameter settings, in the
Implementation Details subsection. Additional ablation configurations are
reported in the appendix.

\bibliography{bitra}
\bibliographystyle{iclr2027_conference}

\newpage
\appendix
\section{Full Experimental Results}
\label{sec:supp_full_results}

We provide complete experimental results using \textbf{Balanced Accuracy
(bAcc)}, \textbf{Recall}, and \textbf{F1 score}. Unless otherwise specified, all
evaluation protocols and implementation settings follow those
described in the main paper.

\subsection{Complete Benchmark Results}
We provide complete bAcc, Recall, and F1 results on all three benchmarks. Tab.~\ref{tab:supp_vif_complete} covers twelve T2V and seven I2V generators on ViF-Bench, Tab.~\ref{tab:supp_genvideo_complete} shows results across ten GenVideo generators, and Tab.~\ref{tab:supp_genbuster_complete} presents results on the in-distribution (ID) GenBuster test set and the out-of-distribution (OOD) GenBuster++ test set under different training-data settings. Across these benchmarks, BiTRA consistently achieves the strongest overall performance. Its gains are particularly evident on I2V generators and the GenBuster++ OOD test set, further demonstrating balanced cross-paradigm detection and strong generalization.

\begin{table}[!t]
\centering

\setlength{\tabcolsep}{1.5pt}
\setlength{\arrayrulewidth}{0.45pt}
\renewcommand{\arraystretch}{1.05}

\resizebox{\textwidth}{!}{%
\begin{tabular}{@{}
    >{\centering\arraybackslash}p{2.3cm}
    >{\centering\arraybackslash}p{1.15cm}|
    *{12}{>{\centering\arraybackslash}p{1.15cm}}|
    *{7}{>{\centering\arraybackslash}p{1.15cm}}|
    >{\centering\arraybackslash}p{1.15cm}
@{}}
\toprule[1.2pt]

\multirow[c]{3}{*}{Method}
&
\multirow[c]{3}{*}{Metric}
&
\multicolumn{12}{c|}{T2V Evaluation}
&
\multicolumn{7}{c|}{I2V Evaluation}
&
\multirow[c]{3}{*}{Avg.}
\\

\cline{3-14}
\cline{15-21}

& &
{\footnotesize Wan2.1}
& {\footnotesize CogV}
& {\footnotesize Wan2.2}
& {\footnotesize Hunyuan}
& {\footnotesize Wan2.2}
& {\footnotesize SkyReels}
& {\footnotesize LTX}
& {\footnotesize Hailuo}
& {\footnotesize Pika}
& {\footnotesize PixVerse}
& {\footnotesize Kling}
& {\footnotesize Sora}
& {\footnotesize Wan2.2}
& {\footnotesize Hunyuan}
& {\footnotesize VACE}
& {\footnotesize Wan2.2}
& {\footnotesize SkyReels}
& {\footnotesize LTX}
& {\footnotesize Gen4}
&
\\[-0.2em]

& &
{\footnotesize -1.3B}
& {\footnotesize -X1.5}
& {\footnotesize -5B}
& {\footnotesize Video}
& {\footnotesize -14B}
& {\footnotesize -V2}
& {\footnotesize -13B}
& {\footnotesize -V2}
& {\footnotesize -V2}
& {\footnotesize -V4.5}
& {\footnotesize -V1}
& {\footnotesize -V2}
& {\footnotesize -5B}
& {\footnotesize Video}
& {\footnotesize -1.3B}
& {\footnotesize -14B}
& {\footnotesize -V2}
& {\footnotesize -13B}
& {\footnotesize -Turbo}
&
\\

\midrule[0.8pt]

\multirow{3}{*}{NSG-VD}
& bAcc
& 50.0 & 49.4 & 50.3 & 50.3 & 50.0 & 49.7
& 49.1 & 50.4 & 48.3 & 48.7 & 49.3 & 49.7
& 49.7 & 49.7 & 50.0 & 49.4 & 49.1 & 50.0 & 50.5
& 49.7 \\

& Recall
& 99.4 & 98.2 & 100.0 & 100.0 & 99.4 & 98.8
& 97.5 & 100.0 & 96.0 & 96.7 & 97.9 & 98.7
& 98.8 & 98.8 & 99.4 & 98.2 & 97.6 & 99.4 & 100.0
& 98.7 \\

& F1
& 66.5 & 66.0 & 66.8 & 66.8 & 66.5 & 66.3
& 65.7 & 66.8 & 65.0 & 65.3 & 65.9 & 66.2
& 66.3 & 66.3 & 66.5 & 66.0 & 65.7 & 66.5 & 66.9
& 66.2 \\

\midrule[0.5pt]

\multirow{3}{*}{ReStraV}
& bAcc
& 43.3 & 54.0 & 37.3 & 53.8 & 41.0 & 56.8
& 37.2 & 57.0 & 58.6 & 40.2 & 46.6 & 47.8
& 38.0 & 55.8 & 49.5 & 47.8 & 55.8 & 45.8 & 55.2
& 48.5 \\

& Recall
& 57.0 & 72.0 & 59.0 & 75.4 & 51.0 & 97.0
& 39.7 & 80.2 & 92.5 & 51.9 & 61.9 & 65.4
& 55.0 & 77.0 & 47.5 & 85.5 & 80.4 & 75.5 & 76.0
& 68.4 \\

& F1
& 50.1 & 61.0 & 48.5 & 62.0 & 46.4 & 69.2
& 38.7 & 65.1 & 69.1 & 46.5 & 53.7 & 55.6
& 47.0 & 63.5 & 48.5 & 62.1 & 64.5 & 58.2 & 62.9
& 56.4 \\

\midrule[0.5pt]

\multirow{3}{*}{STALL}
& bAcc
& 58.3 & 62.0 & 55.3 & 58.8 & 64.5 & 63.5
& 69.6 & 63.7 & 60.2 & 70.8 & 66.5 & 61.0
& 47.3 & 52.8 & 51.5 & 48.5 & 50.0 & 51.0 & 53.3
& 58.3 \\

& Recall
& 51.0 & 58.5 & 45.0 & 51.8 & 63.5 & 61.5
& 73.9 & 61.1 & 54.3 & 76.5 & 67.6 & 57.7
& 29.0 & 40.0 & 37.5 & 31.5 & 34.7 & 36.5 & 38.3
& 51.0 \\

& F1
& 55.0 & 60.6 & 50.1 & 55.7 & 64.1 & 62.8
& 70.8 & 62.7 & 57.7 & 72.4 & 66.9 & 59.7
& 35.5 & 45.9 & 43.6 & 38.0 & 41.0 & 42.7 & 45.0
& 54.2 \\

\midrule[0.5pt]

\multirow{3}{*}{D3}
& bAcc
& 48.5 & 50.9 & 49.7 & 49.2 & 43.9 & 34.7
& 33.7 & 42.8 & 55.0 & 39.3 & 33.0 & 47.0
& 54.6 & 46.7 & 51.2 & 52.5 & 45.5 & 47.2 & 49.8
& 46.1 \\

& Recall
& 50.9 & 55.8 & 53.4 & 52.5 & 41.7 & 23.3
& 21.5 & 39.0 & 64.7 & 32.0 & 17.9 & 48.0
& 63.2 & 47.3 & 56.4 & 58.9 & 45.1 & 48.5 & 55.0
& 46.1 \\

& F1
& 49.7 & 53.2 & 51.5 & 50.8 & 42.6 & 26.3
& 24.5 & 38.3 & 57.9 & 33.6 & 19.8 & 46.3
& 58.2 & 47.1 & 53.6 & 55.3 & 45.2 & 47.9 & 48.2
& 44.7 \\

\midrule[0.8pt]

\multirow{3}{*}{DeMamba}
& bAcc
& 65.5 & 65.8 & 65.8 & 65.9 & 65.8 & 65.8
& 64.1 & 64.2 & 66.9 & 66.8 & 67.0 & 63.7
& 60.0 & 60.3 & 61.8 & 61.8 & 64.0 & 64.1 & 62.5
& 64.3 \\

& Recall
& 99.4 & 100.0 & 100.0 & 100.0 & 100.0 & 100.0
& 96.9 & 97.8 & 100.0 & 100.0 & 100.0 & 96.0
& 88.5 & 89.1 & 92.1 & 92.1 & 96.3 & 96.3 & 92.0
& 96.7 \\

& F1
& 74.2 & 74.5 & 74.5 & 74.6 & 74.5 & 74.5
& 72.9 & 73.2 & 75.1 & 75.1 & 75.2 & 72.5
& 68.9 & 69.2 & 70.7 & 70.7 & 72.8 & 72.9 & 71.0
& 73.0 \\

\midrule[0.5pt]

\multirow{3}{*}{CoCoDetect}
& bAcc
& 82.5 & 82.2 & 82.8 & 83.3 & 83.1 & 82.8
& 80.9 & 84.2 & 86.0 & 85.3 & 86.8 & 81.8
& 81.9 & 82.5 & 59.2 & 82.2 & 81.8 & 82.5 & 86.5
& 82.0 \\

& Recall
& 98.8 & 98.2 & 99.4 & 100.0 & 100.0 & 99.4
& 95.6 & 97.8 & 100.0 & 100.0 & 99.3 & 95.3
& 97.6 & 98.8 & 52.2 & 98.2 & 96.9 & 98.8 & 95.5
& 95.9 \\

& F1
& 85.0 & 84.7 & 85.3 & 85.7 & 85.6 & 85.3
& 83.4 & 86.1 & 87.7 & 87.2 & 88.3 & 83.9
& 84.4 & 85.0 & 56.1 & 84.7 & 84.2 & 85.0 & 87.6
& 83.9 \\

\midrule[0.5pt]

\multirow{3}{*}{AIGVDetect}
& bAcc
& 85.9 & 85.6 & 85.0 & 85.2 & 85.6 & 85.9
& 84.4 & 87.9 & 87.3 & 87.3 & 88.6 & 62.5
& 75.5 & 77.0 & 54.9 & 72.7 & 76.9 & 82.5 & 87.4
& 80.9 \\

& Recall
& 100.0 & 99.4 & 98.2 & 98.2 & 99.4 & 100.0
& 96.9 & 100.0 & 100.0 & 99.3 & 99.3 & 52.7
& 79.1 & 82.2 & 38.0 & 73.6 & 81.5 & 93.3 & 96.4
& 88.8 \\

& F1
& 87.6 & 87.3 & 86.7 & 86.9 & 87.3 & 87.6
& 86.1 & 89.2 & 88.8 & 88.7 & 89.7 & 58.4
& 76.3 & 78.1 & 45.8 & 73.0 & 77.9 & 84.2 & 88.4
& 81.5 \\

\midrule[0.8pt]

\multirow{3}{*}{BusterX++}
& bAcc
& 81.9 & 81.9 & 81.6 & 81.8 & 81.9 & 81.9
& 81.9 & 83.5 & 84.0 & 84.3 & 85.7 & 76.7
& 80.7 & 81.3 & 61.0 & 78.5 & 80.3 & 81.9 & 86.5
& 80.9 \\

& Recall
& 100.0 & 100.0 & 99.4 & 99.4 & 100.0 & 100.0
& 100.0 & 99.3 & 99.3 & 100.0 & 100.0 & 87.8
& 97.6 & 98.8 & 58.3 & 93.3 & 96.3 & 100.0 & 98.2
& 96.2 \\

& F1
& 84.7 & 84.7 & 84.4 & 84.5 & 84.7 & 84.7
& 84.7 & 85.7 & 86.1 & 86.5 & 87.5 & 79.0
& 83.5 & 84.1 & 59.9 & 81.3 & 83.0 & 84.7 & 87.9
& 83.2 \\

\midrule[0.5pt]

\multirow{3}{*}{VideoVeritas}
& bAcc
& 85.9 & 85.0 & 85.3 & 84.9 & 85.9 & 86.2
& 85.9 & 87.1 & 87.7 & 87.3 & 88.6 & 67.6
& 79.5 & 85.3 & 58.9 & 78.5 & 80.9 & 83.4 & 86.9
& 82.7 \\

& Recall
& 99.4 & 97.6 & 98.2 & 96.9 & 99.4 & 100.0
& 99.4 & 99.3 & 100.0 & 98.7 & 97.9 & 62.2
& 86.5 & 98.2 & 45.4 & 84.7 & 88.9 & 94.5 & 92.8
& 91.6 \\

& F1
& 87.6 & 86.7 & 87.0 & 86.5 & 87.6 & 87.9
& 87.6 & 88.5 & 89.0 & 88.6 & 89.5 & 65.7
& 80.8 & 87.0 & 52.5 & 79.8 & 82.3 & 85.1 & 87.7
& 83.5 \\

\midrule[0.5pt]

\multirow{3}{*}{Skyra}
& bAcc
& 97.0 & 96.4 & 92.1 & 94.8 & 96.4 & 95.8
& 95.9 & 96.0 & 96.4 & 96.1 & 94.7 & 91.0
& 87.6 & 93.6 & 79.1 & 84.6 & 79.0 & 83.7 & 79.5
& 91.0 \\

& Recall
& 100.0 & 98.8 & 90.3 & 95.7 & 98.8 & 97.6
& 98.1 & 98.5 & 99.3 & 98.7 & 96.5 & 88.7
& 81.2 & 93.3 & 64.2 & 75.2 & 64.0 & 73.6 & 66.1
& 88.4 \\

& F1
& 97.1 & 96.5 & 92.0 & 94.9 & 96.5 & 95.8
& 96.0 & 96.1 & 96.5 & 96.2 & 94.8 & 90.8
& 86.7 & 93.6 & 75.4 & 82.9 & 75.3 & 81.9 & 76.3
& 90.3 \\

\midrule[0.8pt]

\rowcolor{bitragray}
&
bAcc
& 99.1 & 99.1 & 99.1 & 99.1 & 99.1 & 99.1
& 99.1 & 98.9 & 99.0 & 99.0 & 98.9 & 98.3
& 99.1 & 99.1 & 86.2 & 99.1 & 99.1 & 99.1 & 99.1
& \textbf{98.3} \\

\rowcolor{bitragray}
&
Recall
& 100.0 & 100.0 & 100.0 & 100.0 & 100.0 & 100.0
& 100.0 & 100.0 & 100.0 & 100.0 & 100.0 & 98.7
& 100.0 & 100.0 & 74.2 & 100.0 & 100.0 & 100.0 & 100.0
& \textbf{98.6} \\

\rowcolor{bitragray}
\multirow{-3}{*}{
    \shortstack[c]{
        BiTRA\\
        (Ours)
    }
}
& F1
& 99.1 & 99.1 & 99.1 & 99.1 & 99.1 & 99.1
& 99.1 & 98.9 & 99.0 & 99.0 & 98.9 & 98.3
& 99.1 & 99.1 & 84.3 & 99.1 & 99.1 & 99.1 & 99.1
& \textbf{98.2} \\

\bottomrule[1.2pt]
\end{tabular}%
}

\caption{
Detailed bAcc, Recall, and F1 results (\%) on ViF-Bench across
twelve T2V and seven I2V generators. Each method occupies three rows,
and our BiTRA results are highlighted in gray.
}
\label{tab:supp_vif_complete}

\end{table}

\begin{table}[!t]
\centering

\setlength{\tabcolsep}{1.5pt}
\setlength{\arrayrulewidth}{0.45pt}
\renewcommand{\arraystretch}{1.05}

\resizebox{\textwidth}{!}{%
\begin{tabular}{@{}
    >{\centering\arraybackslash}p{3.0cm}
    >{\centering\arraybackslash}p{1.3cm}|
    *{10}{>{\centering\arraybackslash}p{2.15cm}}|
    >{\centering\arraybackslash}p{1.3cm}
@{}}
\toprule[1.2pt]

\multirow[c]{2}{*}{Method}
&
\multirow[c]{2}{*}{Metric}
&
\multicolumn{10}{c|}{Video Generator}
&
\multirow[c]{2}{*}{Avg.}
\\

\cline{3-12}

& &
{\footnotesize Sora}
& {\footnotesize \shortstack{Morph\\Studio}}
& {\footnotesize Gen2}
& {\footnotesize HotShot}
& {\footnotesize LaVie}
& {\footnotesize Show-1}
& {\footnotesize \shortstack{Moon\\Valley}}
& {\footnotesize Crafter}
& {\footnotesize \shortstack{Model\\Scope}}
& {\footnotesize \shortstack{Wild\\Scrape}}
&
\\

\midrule[0.8pt]

\multirow{3}{*}{NSG-VD}
& bAcc
& 81.7 & 98.3 & 96.7 & 91.7 & 90.8
& 88.3 & 95.8 & 94.2 & 88.4 & 88.8
& 91.5 \\

& Recall
& 68.3 & 98.3 & 100.0 & 92.5 & 87.5
& 80.0 & 98.3 & 94.2 & 78.6 & 82.5
& 88.0 \\

& F1
& 78.9 & 98.3 & 96.8 & 91.7 & 90.5
& 87.3 & 95.9 & 94.2 & 87.1 & 88.0
& 90.9 \\

\midrule[0.5pt]

\multirow{3}{*}{ReStraV}
& bAcc
& 59.3 & 91.9 & 58.0 & 80.6 & 56.2
& 61.3 & 67.1 & 88.5 & 78.9 & 62.2
& 70.4 \\

& Recall
& 68.0 & 100.0 & 63.6 & 100.0 & 49.7
& 65.1 & 61.4 & 99.8 & 99.1 & 48.4
& 75.5 \\

& F1
& 62.6 & 92.5 & 60.2 & 83.8 & 53.2
& 62.7 & 65.1 & 89.6 & 82.4 & 56.2
& 70.8 \\

\midrule[0.5pt]

\multirow{3}{*}{STALL}
& bAcc
& 78.6 & 75.4 & 85.9 & 71.8 & 80.4
& 77.5 & 83.7 & 80.2 & 73.7 & 71.1
& 77.8 \\

& Recall
& 78.6 & 76.4 & 96.3 & 68.4 & 84.0
& 79.4 & 88.5 & 83.6 & 71.3 & 66.3
& 79.3 \\

& F1
& 78.6 & 75.7 & 87.2 & 70.8 & 81.1
& 77.9 & 84.5 & 80.9 & 73.1 & 69.6
& 77.9 \\

\midrule[0.5pt]

\multirow{3}{*}{D3}
& bAcc
& 79.5 & 78.6 & 77.7 & 77.6 & 79.0
& 79.9 & 78.4 & 79.0 & 76.6 & 78.5
& 78.5 \\

& Recall
& 69.6 & 71.9 & 70.1 & 70.0 & 72.1
& 73.7 & 72.2 & 72.1 & 70.3 & 71.5
& 71.4 \\

& F1
& 77.2 & 77.0 & 75.9 & 75.7 & 77.4
& 78.5 & 76.9 & 77.5 & 75.1 & 76.8
& 76.8 \\

\midrule[0.8pt]

\multirow{3}{*}{DeMamba}
& bAcc
& 88.8 & 90.5 & 89.5 & 94.6 & 90.4
& 91.2 & 89.8 & 90.7 & 89.1 & 90.0
& 90.5 \\

& Recall
& 91.3 & 94.7 & 93.1 & 98.2 & 94.3
& 95.3 & 93.8 & 94.7 & 93.7 & 94.0
& 94.3 \\

& F1
& 89.1 & 90.9 & 89.9 & 94.8 & 90.8
& 91.6 & 90.2 & 91.1 & 89.6 & 90.4
& 90.8 \\

\midrule[0.5pt]

\multirow{3}{*}{CoCoDetect}
& bAcc
& 91.1 & 86.6 & 87.2 & 85.7 & 85.0
& 86.7 & 86.5 & 86.7 & 87.0 & 82.5
& 86.5 \\

& Recall
& 90.4 & 99.4 & 99.3 & 97.3 & 98.3
& 97.6 & 99.7 & 99.0 & 98.4 & 89.3
& 96.9 \\

& F1
& 91.0 & 88.1 & 88.6 & 87.2 & 86.8
& 88.0 & 88.1 & 88.1 & 88.3 & 83.6
& 87.8 \\

\midrule[0.5pt]

\multirow{3}{*}{AIGVDetect}
& bAcc
& 90.9 & 98.4 & 99.6 & 94.3 & 99.2
& 96.0 & 99.3 & 99.3 & 91.3 & 85.6
& 95.4 \\

& Recall
& 82.1 & 97.1 & 99.5 & 89.0 & 98.8
& 92.3 & 99.1 & 99.1 & 83.0 & 71.6
& 91.2 \\

& F1
& 65.3 & 95.8 & 98.4 & 91.5 & 98.0
& 93.3 & 96.5 & 98.2 & 88.0 & 81.5
& 90.6 \\

\midrule[0.8pt]

\multirow{3}{*}{BusterX++}
& bAcc
& 91.8 & 94.2 & 94.6 & 93.4 & 93.6
& 93.7 & 95.0 & 94.5 & 93.1 & 90.6
& 93.7 \\

& Recall
& 96.4 & 99.4 & 99.9 & 96.4 & 97.6
& 98.6 & 99.8 & 99.3 & 98.2 & 90.8
& 97.9 \\

& F1
& 92.2 & 94.5 & 94.9 & 93.6 & 93.9
& 94.0 & 95.3 & 94.8 & 93.4 & 90.6
& 93.3 \\

\midrule[0.5pt]

\multirow{3}{*}{VideoVeritas}
& bAcc
& 78.6 & 83.5 & 83.6 & 82.9 & 82.7
& 83.9 & 84.0 & 83.9 & 83.1 & 79.8
& 82.9 \\

& Recall
& 89.3 & 100.0 & 100.0 & 100.0 & 99.7
& 99.3 & 100.0 & 100.0 & 99.7 & 93.1
& \textbf{99.3} \\

& F1
& 80.7 & 85.8 & 85.9 & 85.4 & 85.2
& 86.0 & 86.2 & 86.2 & 85.5 & 82.2
& 82.9 \\

\midrule[0.5pt]

\multirow{3}{*}{Skyra}
& bAcc
& 79.9 & 94.4 & 96.1 & 88.5 & 83.5
& 95.3 & 95.9 & 94.3 & 95.5 & 86.6
& 91.0 \\

& Recall
& 66.3 & 95.9 & 97.9 & 82.7 & 72.0
& 96.2 & 98.1 & 94.3 & 95.6 & 78.6
& 87.8 \\

& F1
& 76.8 & 94.5 & 96.2 & 87.8 & 81.4
& 95.3 & 96.0 & 94.3 & 95.5 & 85.4
& 90.3 \\

\midrule[0.8pt]

\rowcolor{bitragray}
&
bAcc
& 95.5 & 98.6 & 98.5 & 98.1 & 97.8
& 97.4 & 98.6 & 98.5 & 98.6 & 95.4
& \textbf{97.7} \\

\rowcolor{bitragray}
&
Recall
& 92.9 & 100.0 & 100.0 & 99.1 & 98.6
& 97.7 & 100.0 & 100.0 & 100.0 & 94.1
& 98.2 \\

\rowcolor{bitragray}
\multirow{-3}{*}{
    \shortstack[c]{
        BiTRA\\
        (Ours)
    }
}
& F1
& 95.4 & 98.6 & 98.5 & 98.2 & 97.8
& 97.4 & 98.7 & 98.5 & 98.6 & 95.4
& \textbf{97.7} \\

\bottomrule[1.2pt]
\end{tabular}%
}

\caption{
Complete bAcc, Recall, and F1 results (\%) on GenVideo across
ten video generators. Each method occupies three rows, and our
BiTRA results are highlighted in gray.
}
\label{tab:supp_genvideo_complete}

\end{table}

\begin{table}[!t]
\centering

{
\small
\setlength{\tabcolsep}{3pt}
\renewcommand{\arraystretch}{1.06}

\begin{tabularx}{\textwidth}{
    @{}
    l
    *{9}{>{\centering\arraybackslash}X}
    @{}
}
\toprule[1.2pt]

\multirow{2}{*}{Method}
&
\multicolumn{3}{c}{GenBuster Test (ID)}
&
\multicolumn{3}{c}{GenBuster++ (OOD)}
&
\multicolumn{3}{c}{Average}
\\

\cmidrule(lr){2-4}
\cmidrule(lr){5-7}
\cmidrule(lr){8-10}

&
bAcc & Recall & F1
&
bAcc & Recall & F1
&
bAcc & Recall & F1
\\

\midrule[0.8pt]

NSG-VD
& 61.4 & 71.3 & 64.8
& 53.3 & 76.0 & 61.9
& 57.3 & 73.7 & 63.4
\\

ReStraV
& 58.6 & 22.7 & 35.4
& 54.5 & 24.0 & 34.5
& 56.5 & 23.4 & 35.0
\\

STALL
& 69.5 & 73.1 & 70.5
& 72.3 & 68.6 & 71.2
& 70.9 & 70.9 & 70.9
\\

D3
& 60.3 & 64.7 & 62.0
& 50.5 & 46.1 & 48.2
& 55.4 & 55.4 & 55.1
\\

DeMamba
& 91.2 & 92.9 & 91.4
& 86.1 & 77.6 & 84.8
& 88.7 & 85.3 & 88.1
\\

CoCoDetect
& 94.4 & 91.2 & 94.2
& 50.0 & \textbf{100.0} & 66.7
& 72.2 & 95.6 & 80.4
\\

AIGVDetect
& 84.3 & 84.3 & 91.5
& 69.6 & 69.8 & 69.6
& 76.9 & 77.1 & 80.6
\\

BusterX++
& 79.2 & \textbf{97.9} & 83.1
& 81.7 & 95.7 & 84.3
& 80.4 & \textbf{96.8} & 83.7
\\

Skyra
& 89.1 & 82.1 & 88.2
& 84.1 & 74.0 & 82.3
& 86.6 & 78.1 & 85.3
\\

\rowcolor{bitragray}
BiTRA (Ours)
& \textbf{94.9} & 93.4 & \textbf{94.8}
& \textbf{89.8} & 81.8 & \textbf{88.9}
& \textbf{92.3} & 87.6 & \textbf{91.8}
\\

\midrule[0.8pt]

VideoVeritas$^{*}$
& 95.7 & 99.2 & 95.8
& 91.4 & 94.9 & 91.7
& 93.6 & 97.1 & 93.8
\\

\rowcolor{bitragray}
BiTRA$^{*}$ (Ours)
& \textbf{98.0} & \textbf{99.4} & \textbf{98.0}
& \textbf{94.3} & \textbf{98.1} & \textbf{94.5}
& \textbf{96.1} & \textbf{98.8} & \textbf{96.2}
\\

\bottomrule[1.2pt]
\end{tabularx}
}

\caption{
Complete performance comparison (\%) on the GenBuster test set (ID) and the GenBuster++ test set (OOD).  $^{*}$ denotes methods that use additional training data following VideoVeritas~\citep{tanvideoveritas}, while all other methods are trained only on the GenBuster training set as default. The best result within each training-data setting is highlighted in bold.
}
\label{tab:supp_genbuster_complete}

\end{table}

\subsection{Additional Ablation Results}
\label{sec:supp_additional_ablation}

The main paper summarizes the principal findings of the ablation
studies. Here, we provide complete results for the detailed
architectural choices, layer configurations, and training strategies.
Unless otherwise specified, all experiments are conducted on
ViF-Bench using Qwen3-VL-Embedding-2B, with bAcc, Recall, and F1
score as metrics. \textbf{For Selective Hierarchical Artifact Injection (SHAI)}, as shown in Tab.\ref{tab:supp_shai_operations},
bidirectional propagation outperforms its unidirectional variants in
Hierarchical Forgery Abstraction (HFA), and cross-attention performs better than Deep-VRM and
sequence concatenation for global artifact injection. Notably, although position-wise injection, the paradigm shared by DeepStack~\citep{Qwen3-VL} and Deep-VRM~\citep{lin2026deep}, improves over the baseline, it underperforms even sequence concatenation and lags far behind cross-attention, suggesting that simply enlarging the injection capacity without allocating features according to the temporal evolution of forgery artifacts cannot resolve the misalignment. Tab.~\ref{tab:supp_objective_tas}(a) further shows that the
temporal-barycenter objective in $\mathcal{L}_{\mathrm{sel}}$ outperforms PAM, Q-PAD~\citep{cuturi2019differentiable}, and the APR
ranking objective~\citep{rios2021biasing}. \textbf{For Hyper-parameters}, Tab.~\ref{tab:supp_objective_tas}(b) and Tab.~\ref{tab:supp_layer_configuration} show that Hierarchical Forgery Abstraction (HFA), Global Artifact Injection (GAI) and Temporal Attention Smoother (TAS) perform best using four uniformly distributed layers. Accordingly, we
set the number of ViT extraction layers $L_{1}$ and LLM injection
layers $L_{2}$ to $4$. \textbf{For Training Strategies}, Tab.~\ref{tab:supp_finetuning}
demonstrates that jointly adapting the visual encoder and LLM
outperforms adapting either component individually. Among the evaluated strategies, applying LoRA~\citep{hu2022lora} to the visual encoder and fully fine-tuning the LLM achieves the best performance and is adopted in our main experiments as default.

\subsection{Prior-Aligned Supervision Variants}

We  compare the temporal-barycenter objective adopted in our proposed Prior-Aligned Supervision with three alternative objectives. For clarity, we omit the batch dimension and denote the normalized frame-wise injection distribution at the $j$-th LLM injection layer by
$\mathbf{p}_{j}^{v}=\{p_{j,t}^{v}\}_{t=0}^{T-1}$.
All objectives are applied only to I2V samples. Let $K=T/2$ and divide the frames into the early and late sets:
\begin{equation}
\mathcal{E}=\{0,\ldots,K-1\},
\qquad
\mathcal{L}=\{K,\ldots,T-1\}.
\end{equation}

\noindent\textbf{Progressive Attention-Mass (PAM).}
PAM compares the total injection mass assigned to the early and late halves of the video:
\begin{equation}
P_{j}^{\mathrm{early}}
=
\sum_{t\in\mathcal{E}}p_{j,t}^{v},
\qquad
P_{j}^{\mathrm{late}}
=
\sum_{t\in\mathcal{L}}p_{j,t}^{v}.
\end{equation}
It penalizes the model when the total late-frame mass is smaller than the early-frame mass:
\begin{equation}
\mathcal{L}_{\mathrm{PAM}}
=
\frac{1}{L_{2}}
\sum_{j=1}^{L_{2}}
\left[
P_{j}^{\mathrm{early}}
-
P_{j}^{\mathrm{late}}
\right]_{+}^{2},
\end{equation}
where $[x]_{+}=\max(0,x)$. This objective provides a coarse constraint on the relative attention mass of the two temporal halves without explicitly modeling the distribution within each half.

\noindent\textbf{Quantile-Wise Progressive Attention Dominance (Q-PAD).}
Q-PAD compares the distributions of early- and late-frame injection weights through quantile-wise matching. Specifically, we sort the two sets of weights as
\begin{equation}
e_{j,(1)}
\leq \cdots \leq
e_{j,(K)},
\qquad
l_{j,(1)}
\leq \cdots \leq
l_{j,(K)},
\end{equation}
where $\{e_{j,(k)}\}_{k=1}^{K}$ and
$\{l_{j,(k)}\}_{k=1}^{K}$ are the sorted injection weights from
$\mathcal{E}$ and $\mathcal{L}$, respectively. We then require each
late-frame quantile to dominate its corresponding early-frame quantile:
\begin{equation}
\mathcal{L}_{\mathrm{Q\text{-}PAD}}
=
\frac{1}{L_{2}K}
\sum_{j=1}^{L_{2}}
\sum_{k=1}^{K}
\left[
e_{j,(k)}
-
l_{j,(k)}
\right]_{+}^{2}.
\end{equation}
Compared with PAM, Q-PAD considers the distribution of injection weights rather than only their total mass.

\noindent\textbf{All-to-All Progressive Ranking (APR).}
APR imposes a stronger pairwise ranking constraint by requiring every late-frame weight to be no smaller than every early-frame weight:
\begin{equation}
\mathcal{L}_{\mathrm{APR}}
=
\frac{1}{L_{2}K^{2}}
\sum_{j=1}^{L_{2}}
\sum_{l\in\mathcal{L}}
\sum_{e\in\mathcal{E}}
\left[
p_{j,e}^{v}
-
p_{j,l}^{v}
\right]_{+}^{2}.
\end{equation}
This all-to-all constraint explicitly enforces late-frame dominance but can be overly restrictive because it requires every early--late frame pair to satisfy the prescribed ordering.

Here, $[x]_{+}=\max(0,x)$. In contrast to these variants, our temporal-barycenter objective constrains the first temporal moment of the complete injection distribution using the normalized frame coordinates. It therefore preserves continuous temporal-position information without relying on a hard early--late partition or enforcing all pairwise orderings. As shown in Tab.~\ref{tab:supp_objective_tas}(a), the temporal-barycenter objective achieves the best bAcc, Recall, and F1 performance among all compared variants.

\begin{table}[!t]
\centering

\begin{minipage}[t]{0.485\textwidth}
\centering
\small
\setlength{\tabcolsep}{3pt}
\renewcommand{\arraystretch}{1.08}

\begin{tabularx}{\linewidth}{
    @{}
    l
    *{3}{>{\centering\arraybackslash}X}
    @{}
}
\toprule[1.2pt]
Propagation & bAcc & Recall & F1 \\
\midrule[0.8pt]

Top-down
& 97.4
& 97.4
& 97.2 \\

Bottom-up
& 97.8
& 97.5
& 97.6 \\

\rowcolor{bitragray}
Bidirectional
& \textbf{98.3}
& \textbf{98.6}
& \textbf{98.2} \\

\bottomrule[1.2pt]
\end{tabularx}

\vspace{0.3em}
\textbf{(a)} Propagation strategy in HFA.
\end{minipage}
\hfill
\begin{minipage}[t]{0.485\textwidth}
\centering
\small
\setlength{\tabcolsep}{3pt}
\renewcommand{\arraystretch}{1.08}

\begin{tabularx}{\linewidth}{
    @{}
    l
    *{3}{>{\centering\arraybackslash}X}
    @{}
}
\toprule[1.2pt]
Injection & bAcc & Recall & F1 \\
\midrule[0.8pt]

Deep-VRM
& 91
& 88.4
& 90.3 \\

Concat.
& 93.8
& 96.1
& 93.6 \\

\rowcolor{bitragray}
Cross-Attn.
& \textbf{98.3}
& \textbf{98.6}
& \textbf{98.2} \\

\bottomrule[1.2pt]
\end{tabularx}

\vspace{0.3em}
\textbf{(b)} Global artifact injection strategy.
\end{minipage}

\caption{
Detailed ablation studies of SHAI on ViF-Bench.
(a) Bottom-up and Top-down denote shallow-to-deep and deep-to-shallow
feature propagation in Hierarchical Forgery Abstraction (HFA),
respectively.
(b) Deep-VRM and Concat. denote deep residual injection and sequence
concatenation in Global Artifact Injection (GAI), respectively.
All metrics are reported in percentage (\%).
}
\label{tab:supp_shai_operations}

\end{table}

\begin{table}[!t]
\centering

\begin{minipage}[t]{0.485\textwidth}
\centering
\small
\setlength{\tabcolsep}{3pt}
\renewcommand{\arraystretch}{1.08}

\begin{tabularx}{\linewidth}{
    @{}
    l
    *{3}{>{\centering\arraybackslash}X}
    @{}
}
\toprule[1.2pt]
Objective & bAcc & Recall & F1 \\
\midrule[0.8pt]

PAM
& 97.2 & 95.7 & 96.7 \\

Q-PAD
& 97.3 & 96.5 & 96.9 \\

APR
& 97.0 & 97.3 & 96.8 \\

\rowcolor{bitragray}
Temporal barycenter
& \textbf{98.3}
& \textbf{98.6}
& \textbf{98.2} \\

\bottomrule[1.2pt]
\end{tabularx}

\vspace{0.3em}
\textbf{(a)} Prior-aligned supervision objective.
\end{minipage}
\hfill
\begin{minipage}[t]{0.485\textwidth}
\centering
\small
\setlength{\tabcolsep}{3pt}
\renewcommand{\arraystretch}{1.08}

\begin{tabularx}{\linewidth}{
    @{}
    c
    >{\centering\arraybackslash}X
    l
    >{\centering\arraybackslash}X
    @{}
}
\toprule[1.2pt]

Layers & bAcc
& Position & bAcc
\\

\midrule[0.8pt]

1 & 96.8
& Early & 97.3 \\

2 & 97.8
& Late & 97.8 \\

\rowcolor{bitragray}
4 & \textbf{98.3}
& Uniform & \textbf{98.3} \\

8 & 97.8
& -- & -- \\

\bottomrule[1.2pt]
\end{tabularx}

\vspace{0.3em}
\textbf{(b)} Number and placement of TAS layers.
\end{minipage}

\caption{
Detailed comparisons of (a) different objectives for prior-aligned injection supervision and (b) the number and placement of LLM layers selected for TAS on ViF-Bench.
}
\label{tab:supp_objective_tas}
\end{table}

\begin{table}[!t]
\centering

\begin{minipage}[t]{0.485\textwidth}
\centering
\small
\setlength{\tabcolsep}{3pt}
\renewcommand{\arraystretch}{1.04}

\begin{tabularx}{\linewidth}{
    @{}
    l
    *{3}{>{\centering\arraybackslash}X}
    @{}
}
\toprule[1.2pt]
Configuration & bAcc & Recall & F1 \\
\midrule[0.8pt]

\multicolumn{4}{l}{\textit{Number of ViT levels}} \\

1
& 95.6 & 97.1 & 95.3 \\

2
& 97.0 & 97.3 & 96.8 \\

\rowcolor{bitragray}
4
& \textbf{98.3}
& \textbf{98.6}
& \textbf{98.2} \\

8
& 97.5 & 97.5 & 97.2 \\

\midrule[0.6pt]

\multicolumn{4}{l}{\textit{ViT-level placement}} \\

Early
& 97.4 & 97.3 & 97.1 \\

Late
& 96.8 & 95.6 & 96.4 \\

\rowcolor{bitragray}
Uniform
& \textbf{98.3}
& \textbf{98.6}
& \textbf{98.2} \\

\bottomrule[1.2pt]
\end{tabularx}

\vspace{0.3em}
\textbf{(a)} ViT-level configuration for HFA.
\end{minipage}
\hfill
\begin{minipage}[t]{0.485\textwidth}
\centering
\small
\setlength{\tabcolsep}{3pt}
\renewcommand{\arraystretch}{1.04}

\begin{tabularx}{\linewidth}{
    @{}
    l
    *{3}{>{\centering\arraybackslash}X}
    @{}
}
\toprule[1.2pt]
Configuration & bAcc & Recall & F1 \\
\midrule[0.8pt]

\multicolumn{4}{l}{\textit{Number of LLM levels}} \\

1
& 94.0 & 98.2 & 94.1 \\

2
& 96.9 & 95.8 & 96.5 \\

\rowcolor{bitragray}
4
& \textbf{98.3}
& \textbf{98.6}
& \textbf{98.2} \\

8
& 97.5 & 97.5 & 97.2 \\

\midrule[0.6pt]

\multicolumn{4}{l}{\textit{Injection-layer placement}} \\

Early
& 97.8 & 96.3 & 97.4 \\

Late
& 97.6 & 97.1 & 97.3 \\

\rowcolor{bitragray}
Uniform
& \textbf{98.3}
& \textbf{98.6}
& \textbf{98.2} \\

\bottomrule[1.2pt]
\end{tabularx}

\vspace{0.3em}
\textbf{(b)} LLM-level configuration for GAI.
\end{minipage}

\caption{
Effects of layer number and placement on ViF-Bench: (a) ViT levels used for hierarchical artifact abstraction, and (b) LLM layers used for global artifact injection. All metrics are reported in percentage (\%).
}
\label{tab:supp_layer_configuration}
\end{table}

\begin{table}[t]
\centering

\small
\setlength{\tabcolsep}{3pt}
\renewcommand{\arraystretch}{1.08}

\begin{tabularx}{\linewidth}{
    @{}
    ll
    *{3}{>{\centering\arraybackslash}X}
    @{}
}
\toprule[1.2pt]

ViT
& LLM
& bAcc
& Recall
& F1
\\

\midrule[0.8pt]

Adapted
& Frozen
& 88.3
& 90.6
& 87.7 \\

Frozen
& Adapted
& 94.6
& 93.7
& 94.3 \\

\rowcolor{bitragray}
Adapted
& Adapted
& \textbf{98.3}
& \textbf{98.6}
& \textbf{98.2} \\

\midrule[0.6pt]

\rowcolor{bitragray}
LoRA
& Full
& \textbf{98.3}
& \textbf{98.6}
& \textbf{98.2} \\

Full
& LoRA
& 94.1
& 94.5
& 93.9 \\

LoRA
& LoRA
& 95.3
& 97.8
& 95.2 \\

Full
& Full
& 97.2
& 98.3
& 97.1 \\

\bottomrule[1.2pt]
\end{tabularx}

\caption{
Comparison of component adaptation and fine-tuning strategies on ViF-Bench. The upper block determines which components are adapted, while the lower block compares their adaptation strategies.
}
\label{tab:supp_finetuning}
\end{table}

\section{Temporal Input and Attention Variants}
\label{sec:supp_temporal_variants}

We conduct additional experiments to investigate how temporal input
organization and attention masking affect the model's utilization of
forgery cues distributed across video frames. Specifically, we examine
frame dropping, forward-reverse embedding fusion, and bidirectional
attention as alternative strategies to further validate the
effectiveness of BiTRA.

\subsection{Frame Dropping }
\label{sec:supp_frame_dropping}

\paragraph{Experimental Setup.}
We investigate whether the cross-paradigm performance disparity can be
attributed to the temporal positions of the retained frames, and whether
discarding early frames can mitigate the weakness of MLLM-based
detectors on I2V videos. Specifically, we train and evaluate
Qwen3-VL-Embedding-2B under five matched input settings: using the
complete video, dropping the first $k$ frames, and dropping the last
$k$ frames, where $k\in\{1,2\}$. The same frame-dropping rule is applied
during both training and inference. We report the overall bAcc together
with the T2V and I2V Recalls.

\begin{table}[!t]
\centering

\small
\setlength{\tabcolsep}{4pt}
\renewcommand{\arraystretch}{1.08}

\begin{tabularx}{\linewidth}{
    @{}
    l
    *{3}{>{\centering\arraybackslash}X}
    @{}
}
\toprule[1.2pt]

\multirow{2}{*}{Input Setting}
& \multirow{2}{*}{bAcc}
& \multicolumn{2}{c}{Recall}
\\

\cmidrule(lr){3-4}

&
& T2V
& I2V
\\

\midrule[0.8pt]

Full video
& \textbf{89.2}
& 98.2
& 81.4
\\

\midrule[0.5pt]

Drop last ($k=1$)
& 87.8
& 98.7
& 78.5
\\

Drop last ($k=2$)
& 85.6
& 97.7
& 78.2
\\

\midrule[0.5pt]

Drop first ($k=1$)
& 77.8
& 98.6
& 86.7
\\

Drop first ($k=2$)
& 78.1
& \textbf{99.4}
& \textbf{92.3}
\\

\bottomrule[1.2pt]
\end{tabularx}

\caption{
Experimental results of frame dropping analysis on ViF-Bench. bAcc is computed over the
complete test set, while T2V and I2V results are reported using Recall.
Each detector is trained and evaluated with the same input setting.
All results are reported in percentage (\%), with the best result in
each column highlighted in bold.
}
\label{tab:supp_frame_dropping}
\end{table}

\paragraph{Analysis.}
As shown in Tab.~\ref{tab:supp_frame_dropping}, dropping trailing
frames causes a moderate decrease in overall bAcc and reduces I2V
Recall from 81.4\% to approximately 78\%,
as removing these frames reduces discards the most discriminative forgery cues. In contrast, dropping leading frames substantially improves I2V Recall, reaching 92.3\% when the first two frames are removed. This result confirms that the artifact-poor early frames strongly interfere with I2V detection.

Despite the improvement in I2V Recall, dropping leading frames reduces the overall bAcc to below 79\%, indicating a substantial increase in false positives on real videos. One possible explanation is that the first frame of a video typically corresponds to, or is located near, an intra-coded frame (I-frame), which provides relatively complete and stable appearance information without relying on inter-frame prediction. Such information can serve as an important cue for recognizing authentic videos. Removing the leading frames therefore weakens these stable real-content cues and leaves a larger proportion of inter-predicted frames, whose compression and motion-compensation irregularities may be confused with forgery artifacts. Consequently, the detector becomes more biased toward fake predictions, reducing real-video specificity and overall bAcc.

\noindent\textbf{Conclusion.}
The degraded I2V performance primarily results from overemphasizing
artifact-poor early frames, while later frames contain stronger forgery
cues. However, simply discarding early frames improves I2V Recall at
the cost of real-video specificity and overall bAcc, making frame
dropping an ineffective solution. This motivates preserving the
complete video while re-aligning attention with the temporal evolution
of forgery artifacts.

\subsection{Forward--Reverse Video-Embedding Fusion}
\label{sec:supp_bidirectional_input}

\paragraph{Experimental Setup.}
We investigate whether jointly incorporating chronological and reversed
temporal information can improve video-level forgery representations.
Let
$\mathcal{V}=(x_{1},\ldots,x_{T})$ denote a video containing $T$
uniformly sampled frames, where
$x_t\in\mathbb{R}^{H\times W\times 3}$ is the RGB frame at temporal
position $t$, and $H$ and $W$ denote its spatial resolution. From
$\mathcal{V}$, we construct the chronological and reversed frame
sequences as
\begin{equation}
\mathcal{V}_{\mathrm{fwd}}=(x_{1},\ldots,x_{T}),
\qquad
\mathcal{V}_{\mathrm{rev}}=(x_{T},\ldots,x_{1}).
\end{equation}

The two sequences are independently processed by the same
Qwen3-VL-Embedding-2B model. For each forward
pass, we use the final-layer representation of the last token as the
video-level embedding:
\begin{equation}
\mathbf{z}_{\mathrm{fwd}}
=E_{\mathrm{Qwen}}(\mathcal{V}_{\mathrm{fwd}}),
\qquad
\mathbf{z}_{\mathrm{rev}}
=E_{\mathrm{Qwen}}(\mathcal{V}_{\mathrm{rev}}).
\end{equation}
Here,
$E_{\mathrm{Qwen}}(\cdot)$ denotes Qwen3-VL-Embedding-2B followed by
last-token feature extraction, while
$\mathbf{z}_{\mathrm{fwd}},\mathbf{z}_{\mathrm{rev}}
\in\mathbb{R}^{d}$ denote the resulting chronological and reversed
video embeddings, respectively, with $d$ being the embedding
dimension.

We then fuse the chronological and reversed embeddings using a
residual fusion module. Specifically, the two embeddings are first
concatenated and transformed by a feed-forward network (FFN), after
which the transformed feature is added to both original embeddings:
\begin{equation}
\begin{aligned}
\mathbf{z}_{\mathrm{cat}}
&=
\left[
\mathbf{z}_{\mathrm{fwd}};
\mathbf{z}_{\mathrm{rev}}
\right],\\
\mathbf{z}_{\mathrm{fuse}}
&=
\mathbf{z}_{\mathrm{fwd}}
+
\mathbf{z}_{\mathrm{rev}}
+
\operatorname{FFN}
\left(
\mathbf{z}_{\mathrm{cat}}
\right),\\
\hat{y}
&=
\sigma
\left(
\mathbf{W}_{c}\mathbf{z}_{\mathrm{fuse}}
+
b_{c}
\right).
\end{aligned}
\end{equation}
Here, $[\cdot;\cdot]$ denotes feature concatenation, such that
$\mathbf{z}_{\mathrm{cat}}\in\mathbb{R}^{2d}$.
The fusion network
$\operatorname{FFN}:\mathbb{R}^{2d}\rightarrow\mathbb{R}^{d}$
projects the concatenated representation back to the original
embedding dimension. Consequently,
$\mathbf{z}_{\mathrm{fuse}}\in\mathbb{R}^{d}$ contains both the
original directional representations and their learned interactions.
Finally, $\mathbf{W}_{c}\in\mathbb{R}^{1\times d}$ and
$b_{c}\in\mathbb{R}$ are the learnable weight and bias of the binary
classifier, respectively; $\sigma(\cdot)$ denotes the sigmoid function;
and $\hat{y}\in(0,1)$ is the predicted probability that the input video
is fake.
This strategy operates entirely at the video-embedding level. It
requires two complete Qwen3-VL-Embedding-2B forward passes but leaves
the native causal attention mechanism within each encoding pass
unchanged.

\begin{table}[!t]
\centering

\small
\setlength{\tabcolsep}{2.5pt}
\renewcommand{\arraystretch}{1.10}

\begin{tabularx}{\linewidth}{
    @{}
    l
    *{6}{>{\centering\arraybackslash}X}
    @{}
}
\toprule[1.2pt]

\multirow{2}{*}{Method}
&
\multicolumn{3}{c}{bAcc}
&
\multicolumn{3}{c}{Recall}
\\

\cmidrule(lr){2-4}
\cmidrule(lr){5-7}

& Overall & T2V & I2V
& Overall & T2V & I2V
\\

\midrule[0.8pt]

Baseline
& 89.2
& 92.3
& 84.0
& 92.0
& 98.2
& 81.4
\\

Fwd.--Rev. Fusion
& 94.3
& 95.8
& 91.5
& 95.6
& 98.9
& 89.9
\\

\midrule[0.5pt]

\rowcolor{bitragray}
\textbf{BiTRA (Ours)}
& \textbf{98.3}
& \textbf{99.0}
& \textbf{97.2}
& \textbf{98.6}
& \textbf{99.9}
& \textbf{96.3}
\\

\bottomrule[1.2pt]
\end{tabularx}

\caption{
Comparison of forward--reverse video-embedding fusion and BiTRA on
ViF-Bench. For forward--reverse fusion, the chronological and reversed
frame sequences are independently encoded by Qwen3-VL-Embedding-2B,
and their final-layer last-token embeddings are fused for prediction.
All results are reported in percentage (\%), with the best result in
each column highlighted in bold.
}
\label{tab:supp_bidirectional_input}
\end{table}

\paragraph{Analysis.}
As shown in Tab.~\ref{tab:supp_bidirectional_input}, forward--reverse
embedding fusion improves the overall bAcc from 89.2\% to 94.3\%.
The improvement is more pronounced on I2V: its bAcc increases by
7.5 points and its Recall increases by 8.5 points, whereas the
corresponding T2V gains are considerably smaller. This result further
demonstrates that temporal ordering has a substantial influence on I2V
detection. By combining the embeddings obtained from both temporal
orders, the classifier can utilize the natural chronological
representation while incorporating stronger forgery cues from later
I2V frames through the reversed representation.

However, this approach requires two complete forward passes through
Qwen3-VL-Embedding-2B for every video, resulting in substantially
higher computation and inference latency. Its overall bAcc of 94.3\%
also remains below the 98.3\% achieved by BiTRA. In contrast, BiTRA
re-aligns artifact utilization and temporal attention within a single
MLLM processing pipeline, avoiding duplicated video-embedding
computation while achieving better performance.

\noindent\textbf{Conclusion.}
Forward--reverse video-embedding fusion confirms the importance of
temporal ordering for I2V detection. However, it requires two complete
Qwen3-VL-Embedding forward passes, resulting in approximately
$20.3$ TFLOPs per sample, nearly $1.88\times$ the $10.8$ TFLOPs required
by BiTRA. Despite this substantially higher computational cost, its
detection performance remains inferior to BiTRA. These results indicate
that explicitly re-aligning temporal artifacts and attention within a
unified single-pass architecture provides a more accurate and
computationally efficient solution.

\subsection{Causal vs.\ Bidirectional Visual Attention}
\label{sec:supp_attention_variants}

\paragraph{Experimental Setup.}
We investigate whether directly removing the causal constraint among
visual tokens can alleviate temporal attention bias. The baseline
retains the native causal self-attention of the LLM decoder. In the
bidirectional variant, we modify only the visual-to-visual portion of
the attention mask, allowing every visual token to attend to visual
tokens from both preceding and subsequent frames. All remaining
attention-mask rules and model components are kept unchanged.

\begin{table}[!t]
\centering

\small
\setlength{\tabcolsep}{2.5pt}
\renewcommand{\arraystretch}{1.10}

\begin{tabularx}{\linewidth}{
    @{}
    l
    *{5}{>{\centering\arraybackslash}X}
    @{}
}
\toprule[1.2pt]

\multirow{2}{*}{Visual Attention}
&
\multicolumn{3}{c}{bAcc}
&
\multicolumn{2}{c}{Recall}
\\

\cmidrule(lr){2-4}
\cmidrule(lr){5-6}

& Overall & T2V & I2V
& T2V & I2V
\\

\midrule[0.8pt]

Causal
& \textbf{89.2}
& \textbf{92.3}
& 84.0
& \textbf{98.2}
& 81.4
\\

Bidirectional
& 86.8
& 86.2
& \textbf{87.9}
& 96.0
& \textbf{99.4}
\\

\bottomrule[1.2pt]
\end{tabularx}

\caption{
Comparison between causal and bidirectional visual attention on
ViF-Bench. 
}
\label{tab:supp_attention_variants}
\end{table}

\paragraph{Analysis.}
As shown in Tab.~\ref{tab:supp_attention_variants}, bidirectional
visual attention improves I2V bAcc from 84.0\% to 87.9\% and I2V Recall
from 81.4\% to 99.4\%. Meanwhile, the T2V--I2V bAcc gap decreases from
8.3 to 1.7 points. Allowing early-frame visual tokens to access
information from later frames therefore substantially alleviates the
cross-paradigm imbalance. This result further confirms that the native
causal information flow restricts the utilization of the stronger
forgery cues appearing in later I2V frames.

However, this improvement comes at the cost of T2V and overall
performance. T2V bAcc decreases from 92.3\% to 86.2\%, while the
overall bAcc drops from 89.2\% to 86.8\%. Directly replacing causal
visual attention with bidirectional attention disrupts the information
flow learned during MLLM pretraining and removes useful temporal
directionality. Consequently, although bidirectional attention reduces
the excessive preference for early frames, it also degrades the
representations formed under the native causal structure.

\noindent\textbf{Conclusion.}
Bidirectional visual attention alleviates the T2V--I2V imbalance but
sacrifices overall detection performance by disrupting the pretrained
causal information flow. This trade-off motivates BiTRA to preserve
the native causal structure while smoothing excessive temporal
attention bias and improving the utilization of forgery artifacts
distributed throughout the video.

\section{Detailed Diagnostics}
\label{sec:supp_detailed_diagnostics}

The main paper summarizes the key observations leading to Temporal
Artifact--Attention Misalignment. In this section, we provide more
detailed analyses from two complementary perspectives: the temporal
evolution of frame-wise forgery artifacts across generation paradigms
and the layer-wise allocation of causal attention over video frames.

\subsection{Frame-Wise Fake Probability}
\label{sec:supp_frame_probability}

\begin{figure}[!t]
    \centering
    \includegraphics[width=\linewidth]{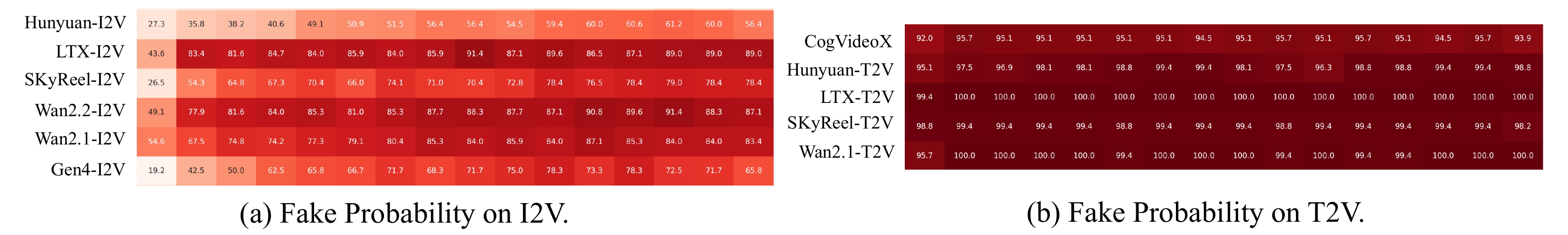}
    \caption{
    Detailed per-generator frame-wise fake probability across real, I2V, and T2V videos on
    ViF-Bench. Each cell reports the mean predicted fake probability
    (\%) at one of $16$ uniformly sampled temporal positions for the
    corresponding video generator. Darker colors indicate
    higher fake probabilities.
    Probabilities are averaged over Effort~\citep{yan2024orthogonal} and DDA~\citep{chen2025dual}.
    }
    \label{fig:supp_frame_probability}
\end{figure}

\paragraph{Experimental Setup.}
We adopt representative SOTA AIGI detectors, \ie, Effort~\citep{yan2024orthogonal} and
DDA~\citep{chen2025dual}, with their officially released checkpoints, as
frame-level forgery probes. Each detector independently processes the
$16$ uniformly sampled frames of every video. We first verify that the
temporal trends are consistent across the two detectors, and then
average their predicted fake probabilities at the same temporal
position for each video generator, producing the heatmap shown in
Fig.~\ref{fig:supp_frame_probability}.

\paragraph{Analysis.}
As shown in Fig.~\ref{fig:supp_frame_probability}, T2V videos generally
exhibit high and temporally stable fake probabilities, indicating that
their forgery artifacts are distributed relatively uniformly throughout
the sequence. In contrast, I2V videos show a distinct progressive
pattern: their fake probabilities are markedly lower in the initial
frames and gradually increase toward later temporal positions. Although
the absolute probabilities vary across generators, this temporal trend
is consistently observed among different I2V models.

This difference is consistent with the conditioning mechanisms of the
two generation paradigms. T2V models synthesize every frame solely from
textual conditions, causing forgery artifacts to appear throughout the
sequence. In contrast, I2V generation is additionally anchored by an
input image, whose realistic visual content strongly influences the
initial frames. As generation proceeds, this constraint gradually
weakens, while generation errors and temporal inconsistencies
accumulate, making the forgery artifacts increasingly distinguishable.

\noindent\textbf{Conclusion.}
Real and T2V videos exhibit relatively stable frame-wise fake
probabilities, whereas I2V videos show progressively increasing fake
probabilities from early to later frames. This paradigm-dependent
temporal artifact distribution provides the basis for diagnosing
Temporal Artifact--Attention Misalignment.

\subsection{Analysis of Temporal Attention Bias}
\label{sec:supp_layerwise_attention}

\paragraph{Experimental Setup.}
We analyze frame-wise attention distributions across the LLM decoder
layers to determine whether the models exhibit a systematic preference
for particular temporal positions.
We compare two open-source pretrained MLLMs, Qwen3-VL-Embedding and InternVL3.
At each LLM layer, we use the final
token as the query and extract its attention weights over all visual
tokens. The weights corresponding to the visual-token interval of each
frame are summed and normalized across the $16$ frames, yielding a
layer-wise frame-attention distribution. The resulting distributions
are further averaged over attention heads and evaluation samples.

\begin{figure}[!t]
    \centering

    \begin{minipage}[t]{0.49\linewidth}
        \centering
        \includegraphics[width=\linewidth]
        {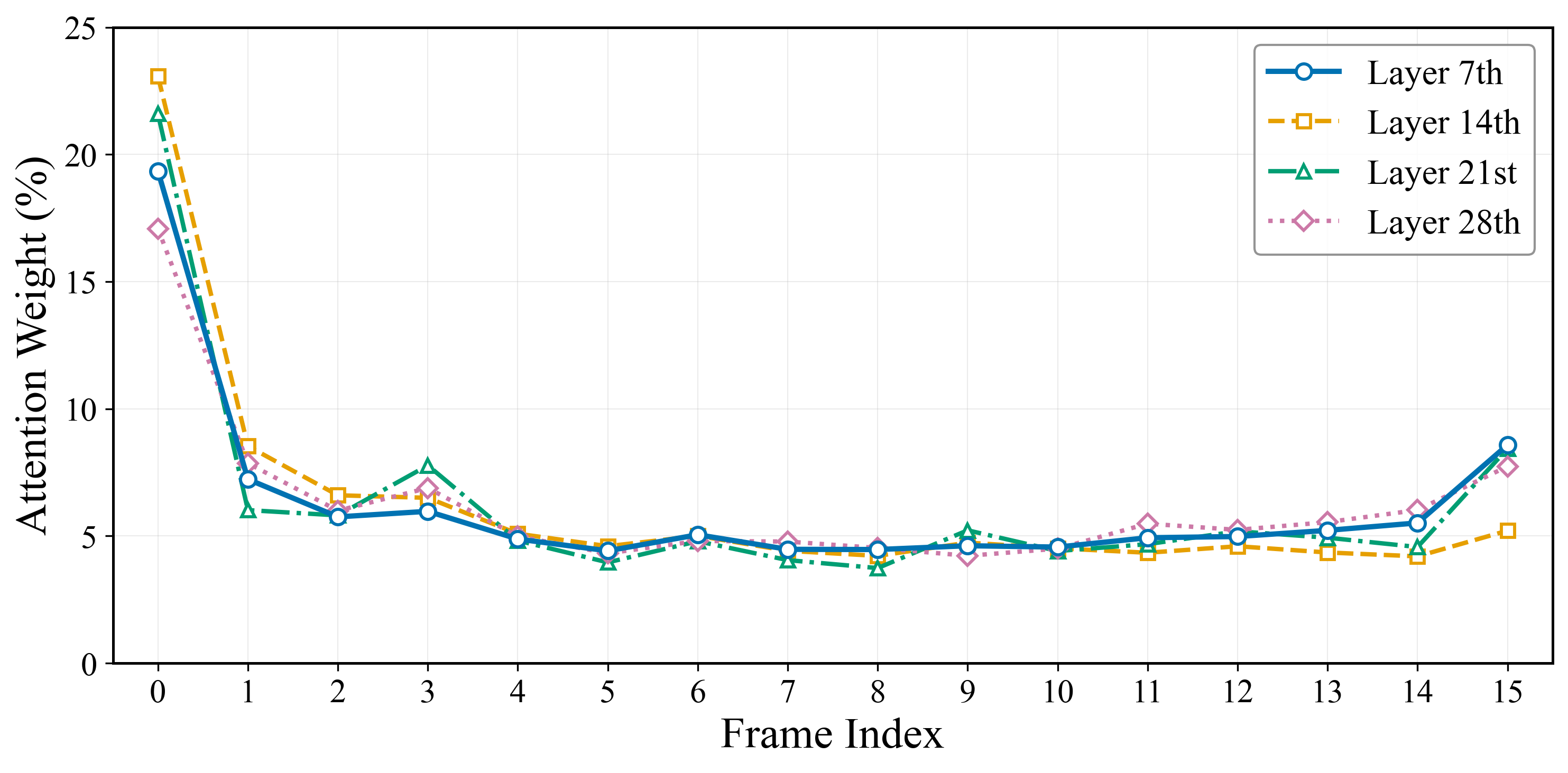}
        \vspace{0.15em}

        {\small\textbf{(a)} Qwen3-VL-Embedding\par}
    \end{minipage}\hfill
    \begin{minipage}[t]{0.49\linewidth}
        \centering
        \includegraphics[width=\linewidth]
        {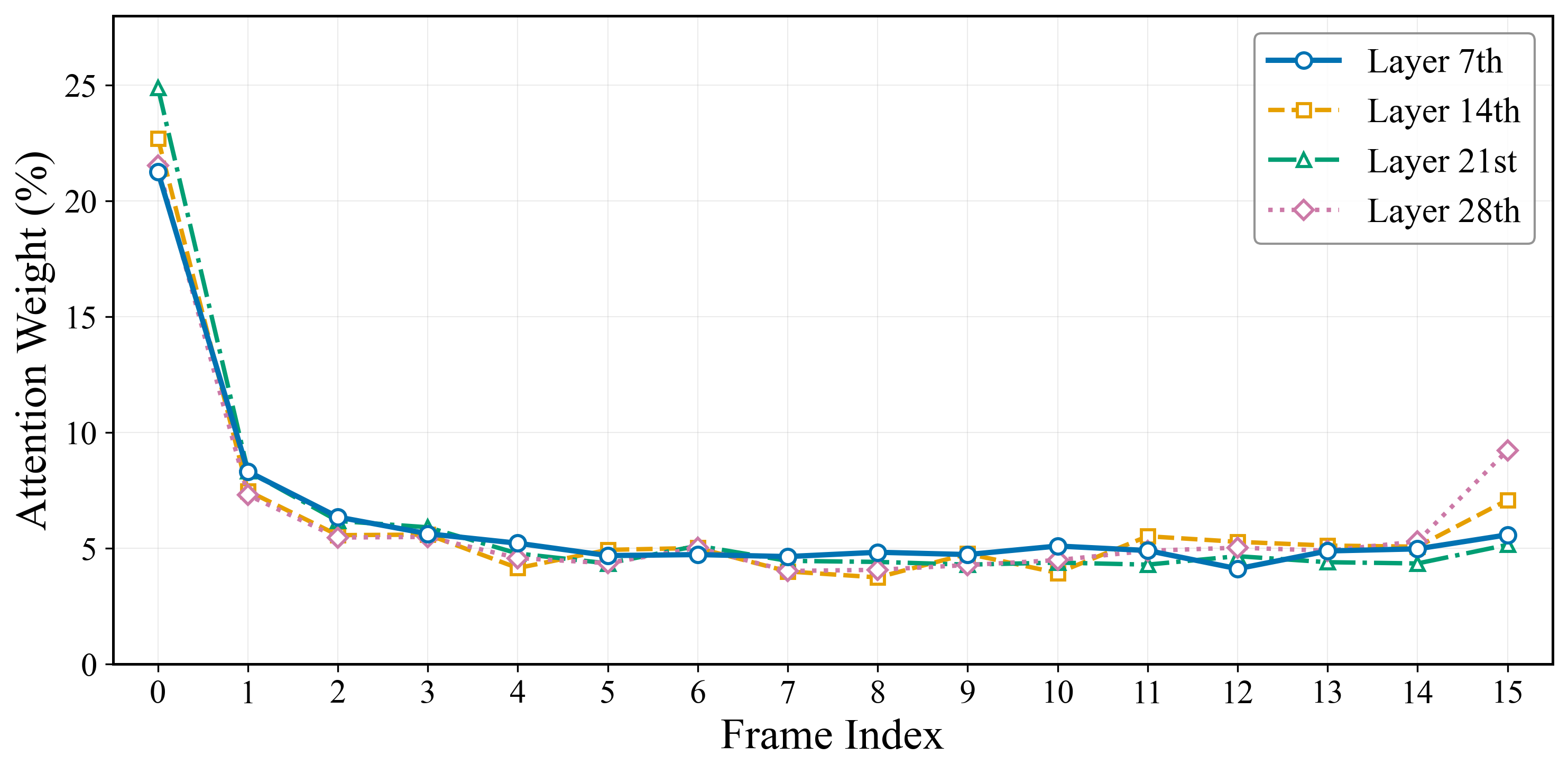}
        \vspace{0.15em}

        {\small\textbf{(b)} InternVL3\par}
    \end{minipage}

    \caption{
    Layer-wise temporal attention distributions of two open-source pretrained MLLMs:
    (a) Qwen3-VL-Embedding and (b) InternVL3. Each curve shows the
    normalized final-token attention allocated to each of the 16 sampled
    frames at a selected LLM decoder layer, averaged over attention heads
    and evaluation samples.
    }
    \label{fig:supp_layerwise_attention}
\end{figure}

\paragraph{Analysis.}
As shown in Fig.~\ref{fig:supp_layerwise_attention}, both Qwen3-VL-Embedding and
InternVL3 exhibit a consistent temporal attention bias across
the LLM decoder layers. In both architectures, the final token allocates
substantially more attention to preceding frames. This shared pattern indicates
that the bias is not specific to a particular MLLM architecture,
but is inherent in the native causal attention mechanism of the LLM
decoder.

Such a temporal preference is particularly unfavorable for I2V
detection. As shown in Sec.~\ref{sec:supp_frame_probability}, I2V
forgery artifacts are relatively weak in early frames and become
increasingly pronounced toward later frames. Excessive attention to
preceding frames therefore limits the utilization of the more
discriminative forgery cues emerging at later temporal positions.

\noindent\textbf{Conclusion.}
Both Qwen3-VL-Embedding and InternVL3 consistently favor preceding
frames across the LLM decoder layers, confirming that temporal
attention bias is shared across different MLLM architectures. This result
further supports our diagnosis of Temporal Artifact--Attention
Misalignment in I2V detection.

\section{Additional Attention Heatmap Visualizations}
\label{sec:supp_attention_visualization}

To qualitatively examine BiTRA's spatial and temporal attention, we
visualize one example from each of ViF-Bench, GenVideo, and GenBuster++.
The first two are I2V videos, while the third is a T2V video. For each
example, we compare attention heatmaps of the baseline and BiTRA using
identical frames and inference settings, where warmer colors indicate
higher prediction-token attention to spatial visual tokens.

\begin{figure}[t]
    \centering
    \includegraphics[width=\linewidth]
    {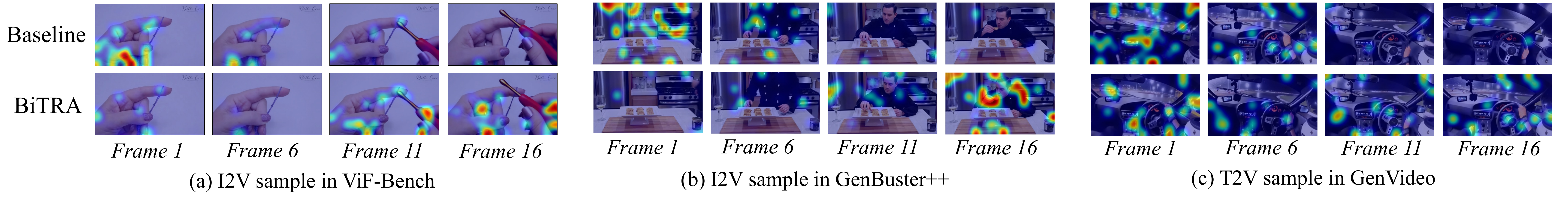}

    \caption{
    Attention heatmap comparisons between the baseline and BiTRA on
    three video examples selected from ViF-Bench, GenVideo,
    and GenBuster++.
    }
    \label{fig:supp_attention_cases}
\end{figure}

As shown in Fig.~\ref{fig:supp_attention_cases}, for the two I2V
examples, the baseline mainly attends to preceding frames, where
forgery artifacts are relatively weak. In contrast, BiTRA progressively
shifts its attention toward later frames and focuses more strongly on
spatial regions containing discriminative forgery cues. This behavior
is consistent with Prior-Aligned Supervision, which applies
$\mathcal{L}_{\mathrm{sel}}$ specifically to I2V samples and guides
artifact selection and injection toward the more informative
middle-to-late frames. For the T2V example, whose forgery artifacts are
more uniformly distributed over time, BiTRA produces a correspondingly
more balanced attention distribution across the video frames. This
pattern reflects the effect of Temporal Attention Smoother (TAS), which
mitigates excessive attention concentration on preceding frames without
forcing the model to favor a particular temporal position. These
results demonstrate that BiTRA neither simply shifts attention toward
later frames nor imposes a fixed temporal distribution. Instead, its
two components jointly adapt attention allocation to the
paradigm-dependent temporal evolution of forgery artifacts.

\end{document}